\documentclass[letterpaper]{article} % DO NOT CHANGE THIS
\usepackage{aaai2027} % DO NOT CHANGE THIS
\usepackage[hyphens]{url} % DO NOT CHANGE THIS
\usepackage{graphicx} % DO NOT CHANGE THIS
\usepackage{natbib} % DO NOT CHANGE THIS AND DO NOT ADD OPTIONS
\usepackage{caption} % DO NOT CHANGE THIS AND DO NOT ADD OPTIONS
\usepackage{amsmath,amssymb}
\usepackage{booktabs}
\usepackage{multirow}

\title{Position-Aware Machine-Generated Text Detection via Contrastive Likelihood Trajectories}
\author{Zheng Chen\corresponding, Jianxiao Tang, Mingshuang Leng, Haohao Huang, Junjie Yu, Anlong Chen}
\affiliations{University of Electronic Science and Technology of China\\
No.~4, Section 2, North Jianshe Road, Chengdu, Sichuan 610054, China\\
\{zchen, chenanlong\}@uestc.edu.cn,\\
\{jianxiaotang, msleng, haohaohuang, yjj2024\}@std.uestc.edu.cn}

\begin{document}

\maketitle

\begin{abstract}
Likelihood-based detectors commonly compress token-level evidence into a position-invariant statistic, obscuring how discriminative information changes along a sequence. We instead score candidate text under two contrastive prompts that encode general machine- and human-writing priors within a single language model. Their rectified log-likelihood differences form position-dependent trajectories: both class responses decay sharply, yet the mean machine--human separation persists and becomes relatively more pronounced toward later positions. Motivated by this persistent later signal, we propose \textsc{ContraDetect}, which emphasizes later evidence through normalized linearly increasing positional weights. The resulting score is differentiable almost everywhere and introduces no classifier head, supporting both frozen zero-shot detection and direct optimization of the scorer with margin-and-anchor objectives. On the full MIRAGE benchmark, the frozen detector achieves the highest AUROC among published training-free baselines in all six DIG/SIG Generate, Polish, and Rewrite partitions, with a macro-AUROC of 0.7679. Fine-tuning on only 500 out-of-domain ImBD pairs, without MIRAGE adaptation, raises macro-AUROC to 0.9897 and macro-averaged true-positive rate at 5\% false-positive rate (TPR@5\%) to 0.9684, exceeding the strongest reported training-based result in every AUROC and TPR@5\% comparison. Beyond analyses of sequence length, domains, source corpora, 17 generators, prompt granularity, and fine-tuning components, we test whether the learned signal transfers across languages. Using the same English prompts and no target-language supervision, the fine-tuned detector achieves a strong macro-AUROC of 0.9827 across seven non-English languages.
\end{abstract}

\begin{links}
    \link{Code}{https://github.com/UESTC1010/ContraDetect}
    \link{Extended version}{https://arxiv.org/abs/2612.10386}
\end{links}

\begin{figure*}[t]
    \centering
    \includegraphics[width=\textwidth]{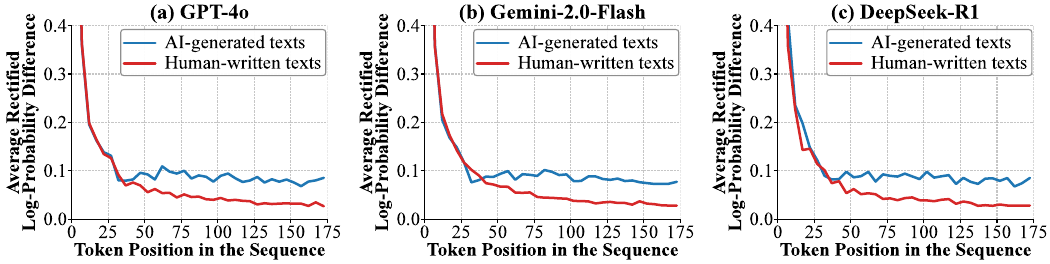}
    \caption{Mean RLPD trajectories from Qwen2.5-3B-Instruct on MIRAGE DIG-Generate (Academic). Each panel compares human texts with outputs from (a) GPT-4o, (b) Gemini-2.0-Flash, or (c) DeepSeek-R1. Both class means decline, with machine texts (blue) remaining higher at later positions.}
    \label{fig:rewrite_results_qwen}
\end{figure*}

\section{Introduction}

Reliable machine-generated text detection must transfer across domains, generators, and languages. Training-free likelihood methods need neither detector-specific labels nor source-generator access, but proxy-model probabilities conflate authorship with fluency, domain familiarity, and contextual predictability. Performance can therefore degrade under shifts in domain, generator, language, or surface form~\cite{sadasivan2023can,krishna2023paraphrasing,wu2026detectrlx}.

Prior work improves likelihood evidence in two relevant directions. One uses rank, entropy, or probability curvature~\cite{gehrmann2019gltr,mitchell2023detectgpt,bao2024fastdetectgpt}, while newer approaches model temporal and spectral structure; these sequence-aware methods establish that token evidence is not position-invariant~\cite{xu2024training,luo2026specdetect,sun2026settles}. The other compares two language models. Binoculars pioneered this paradigm by contrasting closely related observer and performer models~\cite{pmlr-v235-hans24a}; dual-network preference divergence contrasts human- and machine-preference models~\cite{chen2026dualnetwork}; LAPD compares base and aligned models~\cite{wu2026alignment}; and HAPDA uses paired preference models to calibrate token evidence~\cite{jiang-etal-2026-leveraging}. All four derive their contrast from \emph{two} language models. We instead ask whether competing authorship hypotheses can be elicited within a \emph{single} scorer, and whether the resulting directional token contrasts form a useful trajectory.

We elicit these hypotheses with fixed machine- and human-oriented prompts applied to the same scorer. Each token's log-probability difference indicates which hypothesis better predicts it; before rectification, the differences sum \emph{exactly} to a prompt-conditioned sequence log-likelihood ratio. Taking the positive part yields a one-sided Rectified Log-Probability Difference (RLPD) trajectory. Figure~\ref{fig:rewrite_results_qwen} shows a consistent structure across three generators: both class means decay, but machine-written text retains a positive mean advantage at later tokens, making the gap increasingly prominent relative to response magnitude. We call this pattern \emph{persistent later evidence}.

This structure motivates \textsc{ContraDetect}, which aggregates token evidence using normalized linear weights. The weights emphasize later positions without learned pooling or a hard tail boundary. The zero-shot variant (ZS) freezes the scorer; the fine-tuned variant (Adapted) learns from paired examples with a separation margin and a human-response anchor. Both use the same evidence decomposition without a classifier head.

We evaluate on the full MIRAGE benchmark~\cite{fu2025detectanyllm}, with over 93K human--machine pairs spanning five domains, ten source corpora, and 17 source LLMs. Its six partitions cross Disjoint-Input Generation (DIG) and Shared-Input Generation (SIG) with Generate, Polish, and Rewrite, covering direct generation and machine-assisted revision. The frozen variant achieves the highest AUROC among published training-free baselines in every partition. Fine-tuning on only 500 out-of-domain ImBD pairs~\cite{chen2025imitate}, with no MIRAGE supervision, exceeds the strongest reported training-based results on both AUROC and TPR@5\% across all six partitions. We further analyze sensitivity to length, domain, corpus, generator, prompt, and objective. With unchanged English prompts and no target-language supervision, the fine-tuned detector achieves a strong macro-AUROC of 0.9827 across seven non-English languages from DetectRL-X~\cite{wu2026detectrlx}.

Our contributions are threefold:
\begin{itemize}
    \item We formulate token-level authorship evidence as a prompt-conditioned likelihood contrast within a single scoring model, and characterize a trajectory whose mean class separation persists and becomes relatively more pronounced at later positions.
    \item We introduce a unified detector combining normalized position-aware aggregation with optional margin-and-anchor optimization, supporting training-free and fine-tuned use without an additional classifier head.
    \item We provide a full held-out evaluation on MIRAGE across DIG/SIG and Generate/Polish/Rewrite, analyze domain, corpus, generator, length, prompt, and training effects, and demonstrate transfer to seven non-English languages without target-language supervision.
\end{itemize}

\section{Prompt-Conditioned Contrastive Likelihood Trajectories}
\label{sec:contrastive_trajectories}

\subsection{Single-Model Likelihood-Ratio Decomposition}
Let $\mathbf{x}=(x_1,x_2,\ldots,x_T)$ be a text sequence. We evaluate it with the same scoring language model $p_\theta$ under two fixed task contexts: the \textbf{machine-oriented prompt} $\mathcal{P}^+$ asks the model to continue under general machine-writing characteristics, and the \textbf{human-oriented prompt} $\mathcal{P}^-$ specifies general human-writing characteristics.
These prompts are explicit task priors and part of the detector; the same templates are used across domains, generators, and languages. Supplementary Material, Section~F presents the \emph{Brief}, \emph{Standard}, and \emph{Detailed} variants, whose effect is isolated in Figure~\ref{fig:prompt_granularity}.

For each observed token, we define the signed prompt-conditioned contrast $\ell_t$ and its positive part, the \emph{Rectified Log-Probability Difference} (RLPD):
\begin{equation}
\ell_t
=
\log
\frac{p_\theta(x_t\mid\mathcal{P}^+,\mathbf{x}_{<t})}
{p_\theta(x_t\mid\mathcal{P}^-,\mathbf{x}_{<t})},
\qquad
d_t=[\ell_t]_+.
\label{eq:rlpd}
\end{equation}
The sign of $\ell_t$ indicates which context better predicts $x_t$. Since the detector accumulates evidence for machine authorship, the positive-part operator makes the statistic asymmetric: it retains machine-oriented support, clips neutral or human-oriented evidence to zero, and prevents cancellation across positions, defining the one-sided RLPD trajectory.

Autoregressive factorization gives the exact identity
\begin{equation}
\sum_{t=1}^{T}\ell_t
=
\log
\frac{p_\theta(\mathbf{x}\mid\mathcal{P}^+)}
{p_\theta(\mathbf{x}\mid\mathcal{P}^-)}.
\label{eq:sequence_prompt_ratio}
\end{equation}
The signed trajectory therefore exactly decomposes a prompt-conditioned sequence log-likelihood ratio. Any additive tokenwise term shared by the two prompted log-probabilities cancels from $\ell_t$, making the contrast insensitive to common-offset components of token difficulty. Unlike the two-model contrastive detectors discussed above, our parameters $\theta$ are shared and only the task context changes. Because these contexts are prompts rather than estimated class-conditional distributions, the ratio is interpreted as directional prompt evidence rather than posterior odds.

\subsection{Empirical Trajectory Structure}
\label{sec:decay_phenomenon}

Let $\widehat{\mu}_{y}(t)$ denote the empirical mean RLPD at position $t$ for class $y\in\{\mathrm{ai},\mathrm{hu}\}$, and let $\widehat{\Delta}_t=\widehat{\mu}_{\mathrm{ai}}(t)-\widehat{\mu}_{\mathrm{hu}}(t)$ be the mean class gap. Figure~\ref{fig:rewrite_results_qwen} shows two coupled trends: both class means decline, whereas $\widehat{\Delta}_t$ remains positive rather than shrinking proportionally after the early region. The resulting increase in relative prominence is the empirical pattern we call \emph{persistent later evidence}. Although MIRAGE Generate reuses a 30-token human prefix~\cite{fu2025detectanyllm}, the same late-position prominence persists across Polish, Rewrite, non-English DetectRL-X subsets, and fixed-length document cohorts (Supplementary Sections~A and~J).

This pattern differs from late-stage stability based on second-order fluctuations of raw likelihood~\cite{sun2026settles}: here the signal is the class-conditional mean of a first-order, directional prompt contrast. This observation motivates non-uniform aggregation over the RLPD trajectory; the following section introduces a minimal normalized linear instantiation grounded in a conditional signal-to-noise criterion.

\section{Methodology}
\label{sec:methodology}

\begin{figure*}[t]
    \centering
    \includegraphics[width=0.95\textwidth]{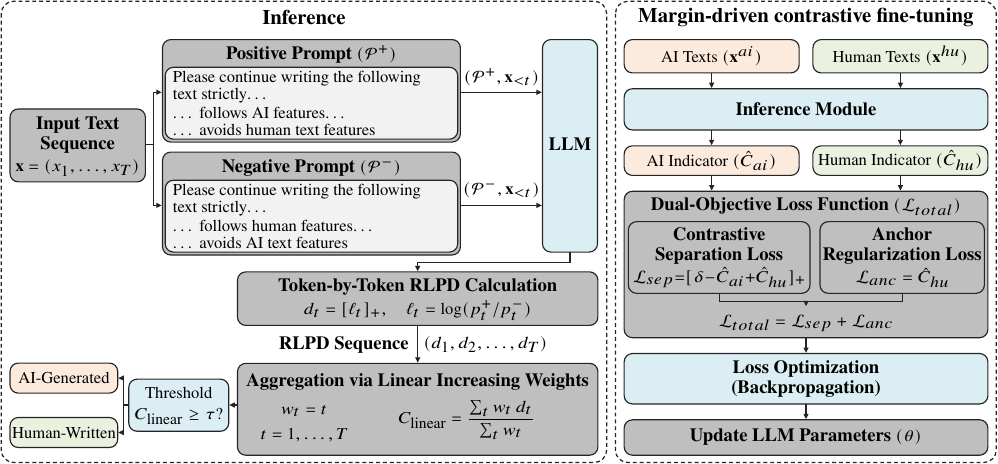}
    \caption{Architecture of \textsc{ContraDetect}. The two prompts assign probabilities $p_t^\pm=p_\theta(x_t\mid\mathcal P^\pm,\mathbf{x}_{<t})$ to the same token. The aggregate score ranks documents; a threshold $\tau$ gives a binary decision. Fine-tuning separates paired scores and anchors human scores.}
    \label{fig:architecture}
\end{figure*}

\subsection{Position-Aware Trajectory Aggregation}

Figure~\ref{fig:architecture} shows how we convert the RLPD trajectory into a scalar \emph{ContraDetect score}. For any nonnegative positional weights $\mathbf{w}\ne\mathbf{0}$, the general score is $C_{\mathbf{w}}(\mathbf{x})=(\mathbf{w}^{\top}\mathbf{d})/(\mathbf{1}^{\top}\mathbf{w})$. This separates the position-aware aggregation principle from any particular weighting profile.

To characterize a desirable profile, condition on the observed length $T$ and let $\boldsymbol{\Delta}$ be the class-mean RLPD gap and $\boldsymbol{\Sigma}$ the pooled within-class covariance. A natural scale-invariant design target is the Fisher separation criterion; when $\boldsymbol{\Sigma}$ is positive definite, its unconstrained optimum is
\begin{equation}
    \mathcal{F}(\mathbf{w})
    =
    \frac{(\mathbf{w}^{\top}\boldsymbol{\Delta})^2}
    {\mathbf{w}^{\top}\boldsymbol{\Sigma}\mathbf{w}},
    \qquad
    \mathbf{w}^{\star}\propto
    \boldsymbol{\Sigma}^{-1}\boldsymbol{\Delta}.
\label{eq:fisher_main}
\end{equation}
We treat Equation~\eqref{eq:fisher_main} as an analytical design target rather than a data-dependent estimator, since computing $\boldsymbol{\Sigma}^{-1}\boldsymbol{\Delta}$ directly requires labeled covariance estimates.

We use persistent later evidence to construct a label-free monotone surrogate. Under a diagonal covariance approximation, $w_t^\star\propto\Delta_t/\sigma_t^2$; when these ratios are nonnegative and grow approximately linearly with relative position, the minimal parameter-free approximation to their increasing component is $w_t\propto t$. We instantiate this profile as
\begin{equation}
C_{\mathrm{linear}}(\mathbf{x})
=
\frac{\sum_{t=1}^T t\,d_t}{\sum_{t=1}^T t}.
\label{eq:linear_weights}
\end{equation}
The weights $\alpha_t=2t/[T(T+1)]$ give a convex average with no learned parameters or tail cutoff. On the fixed stratified MIRAGE subset (Supplementary Table~2), uniform, linear, and square-root weights yield macro-AUROC/TPR@5\% of 0.691/0.137, 0.770/0.181, and 0.750/0.165 for ZS, versus 0.987/0.960, 0.989/0.969, and 0.989/0.967 for Adapted. Linear weighting delivers a substantial zero-shot gain (+0.079 AUROC) and achieves the highest adapted TPR@5\% (0.969). With linear weights, using signed rather than rectified contrasts lowers ZS to 0.511/0.106 and Adapted to 0.896/0.874.

\subsection{Margin-Driven Contrastive Fine-Tuning}
\label{sec:contrastive_finetuning}

In the training-free setting, score separation is inherited from the pretrained scorer. Fine-tuning instead adapts the scorer end-to-end while preserving the same RLPD construction and linear aggregation.

For a paired machine-generated text $\mathbf{x}^{ai}$ and human-written text $\mathbf{x}^{hu}$, let $\hat{C}_{ai}=C_{\mathrm{linear}}(\mathbf{x}^{ai};\theta)$ and $\hat{C}_{hu}=C_{\mathrm{linear}}(\mathbf{x}^{hu};\theta)$. The aggregation introduces no score-specific learned parameters or classifier head. Because the prompted log-likelihoods and positive-part operation are differentiable almost everywhere, these scores can be optimized end-to-end using standard subgradients at zero. The following terms are evaluated per pair and averaged over the batch to optimize the trainable scorer parameters $\theta$:

\begin{equation}
    \min_{\theta} \mathcal{L}_{total} = \mathcal{L}_{sep} + \mathcal{L}_{anc}.
\end{equation}

The first term, the \textbf{Contrastive Separation Loss ($\mathcal{L}_{sep}$)}, is a pairwise hinge with a predefined margin $\delta$. It encourages the machine-text score to exceed the human-text score by at least $\delta$:
\begin{equation}
    \mathcal{L}_{sep} = \max\left(0, \, \delta - (\hat{C}_{ai} - \hat{C}_{hu})\right).
\end{equation}
For $\delta>0$, this loss upper-bounds the paired ranking error:
\begin{equation}
    \mathbf{1}\!\left\{\hat{C}_{ai}\le\hat{C}_{hu}\right\}
    \le
    \frac{\mathcal{L}_{sep}}{\delta}.
\label{eq:ranking_bound}
\end{equation}
Thus, $\mathcal{L}_{sep}/\delta$ provides a convex upper bound on the paired ranking error with respect to the scalar gap. Because ImBD pairs a human text with its machine revision, a shared additive content effect also cancels from the gap under the paired-effects model formalized in the Supplementary Material.

The second term, the \textbf{Anchor Regularization Loss ($\mathcal{L}_{anc}$)}, anchors the otherwise underdetermined score origin. Because the separation term controls only a relative difference, both scores could otherwise increase together. RLPD values and aggregation weights are nonnegative, so $\hat{C}_{hu}\ge 0$ by construction; we therefore penalize the human-text score directly:
\begin{equation}
    \mathcal{L}_{anc} = \hat{C}_{hu}.
\end{equation}

Because the anchor continues to penalize positive human scores even after the margin is met, it contributes document-dependent gradients during training that refine cross-pair ranking rather than merely fixing a post-hoc score origin, as reflected in Table~\ref{tab:finetuning_ablation}.

%%%%%%%%%%%%%%%%%%%%%%%%%%%%%%%%%%%%%%%%%%%%%%%%%%%%%%%%%%%%%%%%%%%%%%%%%%%%%%%
% SECTION 5: EXPERIMENTS
%%%%%%%%%%%%%%%%%%%%%%%%%%%%%%%%%%%%%%%%%%%%%%%%%%%%%%%%%%%%%%%%%%%%%%%%%%%%%%%
\section{Experiments}
\label{sec:experiments}

\begin{table*}[t]
    \centering
    \footnotesize
    \setlength{\tabcolsep}{1.0pt}
    \renewcommand{\arraystretch}{1.08}
    \begin{tabular*}{\textwidth}{@{\extracolsep{\fill}}l*{12}{c}@{}}
        \toprule
        \multirow{3}{*}{\textbf{Method}}
        & \multicolumn{6}{c}{\textbf{DIG}}
        & \multicolumn{6}{c}{\textbf{SIG}} \\
        \cmidrule(lr){2-7} \cmidrule(lr){8-13}
        & \multicolumn{2}{c}{\textbf{Generate}}
        & \multicolumn{2}{c}{\textbf{Polish}}
        & \multicolumn{2}{c}{\textbf{Rewrite}}
        & \multicolumn{2}{c}{\textbf{Generate}}
        & \multicolumn{2}{c}{\textbf{Polish}}
        & \multicolumn{2}{c}{\textbf{Rewrite}} \\
        \cmidrule(lr){2-3} \cmidrule(lr){4-5} \cmidrule(lr){6-7}
        \cmidrule(lr){8-9} \cmidrule(lr){10-11} \cmidrule(lr){12-13}
        & AUROC & TPR & AUROC & TPR & AUROC & TPR
        & AUROC & TPR & AUROC & TPR & AUROC & TPR \\
        \midrule
        \multicolumn{13}{l}{\textit{Training-free methods}} \\
        Likelihood~\shortcite{solaiman2019release}       & 0.4936 & 0.0147 & 0.4653 & 0.0214 & 0.4337 & 0.0148 & 0.4968 & 0.0145 & 0.4599 & 0.0233 & 0.4319 & 0.0111 \\
        LRR~\shortcite{su2023detectllm}                  & 0.5215 & 0.0701 & 0.4081 & 0.0200 & 0.3930 & 0.0188 & 0.5214 & 0.0657 & 0.4076 & 0.0238 & 0.3978 & 0.0174 \\
        DNA-GPT~\shortcite{yang2024dnagpt}               & 0.5733 & 0.0776 & 0.4771 & 0.0309 & 0.4453 & 0.0251 & 0.5759 & 0.0813 & 0.4788 & 0.0340 & 0.4457 & 0.0258 \\
        NPR~\shortcite{su2023detectllm}                  & 0.6120 & 0.0191 & 0.5071 & 0.0318 & 0.4710 & 0.0226 & 0.6088 & 0.0185 & 0.5074 & 0.0293 & 0.4738 & 0.0177 \\
        DetectGPT~\shortcite{mitchell2023detectgpt}      & 0.6402 & 0.0275 & 0.5469 & 0.0355 & 0.5061 & 0.0283 & 0.6353 & 0.0193 & 0.5434 & 0.0309 & 0.5079 & 0.0239 \\
        Fast-DetectGPT~\shortcite{bao2024fastdetectgpt}  & 0.7768 & \textbf{0.4310} & 0.5720 & 0.1189 & 0.5455 & 0.1025 & 0.7706 & 0.4200 & 0.5727 & 0.1238 & 0.5480 & 0.1097 \\
        Binoculars~\shortcite{pmlr-v235-hans24a}          & 0.7829 & 0.3970 & 0.6139 & 0.1040 & 0.6039 & 0.1290 & 0.7768 & \textbf{0.4210} & 0.6229 & 0.1070 & 0.6083 & 0.1350 \\
        \textsc{ContraDetect-ZS} & \textbf{0.8026} & 0.1915 & \textbf{0.7361} & \textbf{0.1607} & \textbf{0.7602} & \textbf{0.1932} & \textbf{0.8058} & 0.2197 & \textbf{0.7369} & \textbf{0.1515} & \textbf{0.7658} & \textbf{0.1901} \\
        \midrule
        \multicolumn{13}{l}{\textit{Training-based methods}} \\
        RoBERTa-Base~\shortcite{liu2019roberta}       & 0.5523 & 0.1250 & 0.4859 & 0.0460 & 0.5020 & 0.0569 & 0.5368 & 0.1101 & 0.4741 & 0.0395 & 0.5099 & 0.0668 \\
        RoBERTa-Large~\shortcite{liu2019roberta}      & 0.4716 & 0.0871 & 0.5171 & 0.0633 & 0.5570 & 0.0895 & 0.4703 & 0.0910 & 0.5150 & 0.0702 & 0.5576 & 0.0762 \\
        HAPDA~\shortcite{jiang-etal-2026-leveraging}  & 0.4608 & 0.0680 & 0.5499 & 0.0880 & 0.5560 & 0.1210 & 0.4567 & 0.0820 & 0.5367 & 0.0780 & 0.5561 & 0.1130 \\
        ImBD~\shortcite{chen2025imitate}              & 0.8597 & 0.4065 & 0.7888 & 0.2730 & 0.7825 & 0.2933 & 0.8612 & 0.4183 & 0.7951 & 0.3036 & 0.7694 & 0.2868 \\
        DetectAnyLLM~\shortcite{fu2025detectanyllm}   & 0.9525 & 0.7770 & 0.9297 & 0.7756 & 0.9234 & 0.7778 & 0.9526 & 0.7722 & 0.9316 & 0.7779 & 0.9158 & 0.7574 \\
        SV-Detect~\shortcite{vishnyakov2026svdetect} & 0.9777 & 0.8862 & 0.9113 & 0.6414 & 0.9105 & 0.6437 & 0.9779 & 0.8839 & 0.9089 & 0.6291 & 0.9039 & 0.6169 \\
        \textsc{ContraDetect-Adapted} & \textbf{0.9993} & \textbf{0.9986} & \textbf{0.9827} & \textbf{0.9453} & \textbf{0.9864} & \textbf{0.9566} & \textbf{0.9994} & \textbf{0.9980} & \textbf{0.9834} & \textbf{0.9501} & \textbf{0.9870} & \textbf{0.9615} \\
        \bottomrule
    \end{tabular*}
    \caption{Performance on MIRAGE under Disjoint-Input Generation (DIG) and Shared-Input Generation (SIG). We report AUROC and TPR@5\% for Generate, Polish, and Rewrite. Bold marks the best result per training-free/training-based group, partition, and metric. Both \textsc{ContraDetect} variants lead AUROC throughout their groups; \textsc{ContraDetect-Adapted} also leads every TPR@5\% comparison.}
    \label{tab:results_all}
\end{table*}

\subsection{Setup}
\label{sec:exp_setup}

\paragraph{Benchmark and Metrics.}
We evaluate all 93,837 human--machine pairs in the official MIRAGE benchmark without sampling or text cleaning. MIRAGE spans five domains, ten source corpora, and 17 source LLMs, and crosses Disjoint-Input Generation (DIG) and Shared-Input Generation (SIG) with Generate, Polish, and Rewrite, yielding six partitions. We report AUROC and TPR at 5\% false-positive rate (TPR@5\%); metric definitions and partition statistics are provided in the Supplementary Material.

\begin{figure}[t]
    \centering
    \includegraphics[width=\columnwidth]{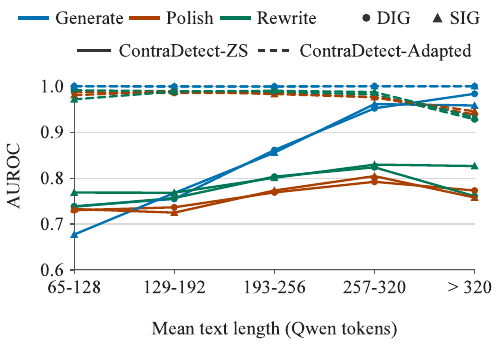}
    \caption{Performance by sequence length on MIRAGE. Buckets are defined by the mean Qwen token count of each matched human--AI pair, and each point reports AUROC within that bucket.}
    \label{fig:length_sensitivity}
\end{figure}

\paragraph{Baselines and Training Protocol.}
Qwen2.5-3B-Instruct matches the scale of GPT-Neo-2.7B in ImBD, DetectAnyLLM, and SV-Detect (trained on polish pairs). These three models and Adapted train on the same 500 ImBD pairs. ZS freezes the scorer; neither variant tunes prompts or parameters on MIRAGE. We ran Binoculars and HAPDA with Qwen2.5-3B-family models; other baseline scores in Table~\ref{tab:results_all} come from published MIRAGE evaluations~\cite{fu2025detectanyllm,vishnyakov2026svdetect} with their original configurations. Adaptation improves all five backbones tested, including Qwen2.5-7B (0.700 to 0.953 AUROC; Supplementary Table~12).

\subsection{Main Results}
\label{sec:main_results}

Table~\ref{tab:results_all} first compares training-free detectors. \textsc{ContraDetect-ZS} achieves the highest AUROC in all six partitions. Binoculars is the strongest direct baseline by AUROC, yet \textsc{ContraDetect-ZS} leads it by 0.0197--0.0290 on Generate, 0.1140--0.1222 on Polish, and 0.1563--0.1575 on Rewrite. This widening advantage under revision suggests that prompt-conditioned contrasts better preserve discriminative evidence when surface form is altered. At TPR@5\%, \textsc{ContraDetect-ZS} leads all four Polish/Rewrite partitions, whereas Fast-DetectGPT and Binoculars lead DIG- and SIG-Generate, respectively. With Qwen2.5-3B on the diagnostic subset, DIG-Generate AUROC is 0.776 for Fast-DetectGPT and 0.807 for ZS. Across the six partitions, Lastde and SpecDetect achieve macro-AUROC/TPR@5\% of 0.546/0.117 and 0.573/0.126, respectively (Supplementary Section~J).

\textsc{ContraDetect-Adapted} ranks first in all six partitions: AUROC exceeds 0.982 and TPR@5\% exceeds 0.945. Relative to the strongest other trained detector in each partition, the gains are 0.0215--0.0712 in AUROC and 0.1124--0.2041 in TPR@5\%, with the largest gains on Rewrite. Training on 500 ImBD pairs improves both overall ranking and detection at low false-positive rates across all three tasks.

\subsection{Analysis}
\label{sec:analysis}

\paragraph{Performance by Sequence Length.}
\label{sec:length_sensitivity}
Figure~\ref{fig:length_sensitivity} reveals a task-dependent, non-monotonic relationship between sequence length and AUROC. Only 1.58\% and 1.37\% of pairs fall in the 65--128 and $>$320 buckets, respectively; we focus on 129--320 tokens. Within this range, the Generate AUROC of \textsc{ContraDetect-ZS} rises by about 0.20 under both DIG and SIG, while its Polish and Rewrite performance improves more moderately; \textsc{ContraDetect-Adapted} varies little and remains above 0.975 in all six partitions. Beyond 320 tokens, the revision curves of \textsc{ContraDetect-ZS} flatten or decline, while \textsc{ContraDetect-Adapted} falls to 0.928--0.945 on Polish and Rewrite despite remaining near-perfect on Generate. This contrast does not appear to be explained by sample size alone because the revision subsets are larger than their Generate counterparts. Limited adaptation coverage offers a plausible complementary explanation: only 6 of the 500 ImBD pairs exceed 320 mean tokens, and none contains a machine-rewritten text above that length. Because the buckets contain different naturally occurring texts, length remains confounded with corpus composition; we therefore interpret the results as length-stratified robustness rather than a causal effect of length.

\begin{figure}[!b]
    \centering
    \includegraphics[width=\columnwidth]{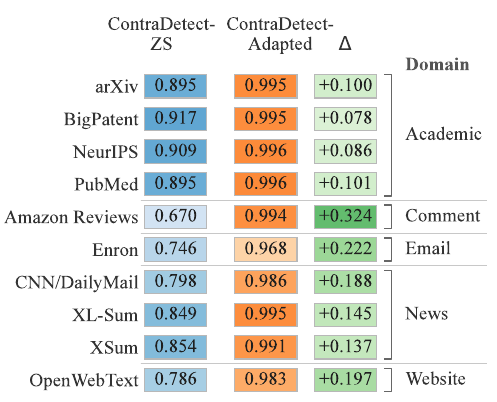}
    \caption{Performance across MIRAGE domains and source corpora. Each row pools all paired examples from one of ten source corpora across DIG, SIG, Generate, Polish, and Rewrite; cells report AUROC for \textsc{ContraDetect-ZS} and \textsc{ContraDetect-Adapted}, and their difference.}
    \label{fig:domain_sensitivity}
\end{figure}

\begin{figure*}[t]
    \centering
    \includegraphics[width=\textwidth]{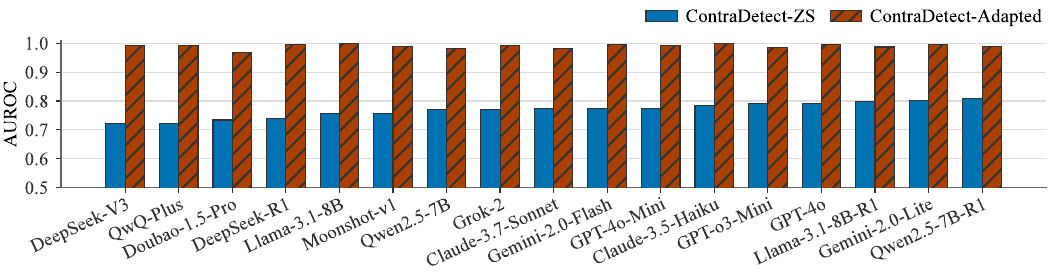}
    \caption{Performance across MIRAGE source LLMs. For each of the 17 source LLMs, we pool all paired examples across DIG, SIG, Generate, Polish, and Rewrite and report AUROC for \textsc{ContraDetect-ZS} and \textsc{ContraDetect-Adapted}.}
    \label{fig:generation_model_sensitivity}
\end{figure*}
\begin{figure}[t]
    \centering
    \includegraphics[width=\columnwidth]{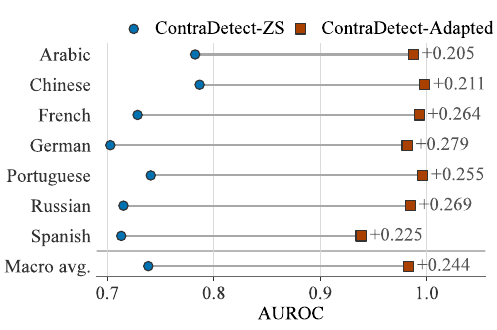}
    \caption{Cross-lingual performance across seven non-English languages. Results are computed on matched human/LLM examples drawn from DetectRL-X.}
    \label{fig:cross_lingual}
\end{figure}

\paragraph{Performance across Domains and Source Corpora.}
Figure~\ref{fig:domain_sensitivity} reveals substantial cross-corpus variation for \textsc{ContraDetect-ZS}: academic corpora are consistently easiest, whereas Amazon Reviews, Enron, and OpenWebText are hardest. This pattern suggests that its likelihood contrast remains partly coupled to corpus-specific properties. \textsc{ContraDetect-Adapted} improves every corpus, with the largest gains on the weakest \textsc{ContraDetect-ZS} corpora, sharply reducing cross-corpus variation rather than producing a uniform shift. Enron and OpenWebText remain the lowest-performing corpora under \textsc{ContraDetect-Adapted}, identifying email and heterogeneous web text as the principal residual challenges within MIRAGE.

\paragraph{Performance across Source LLMs.}
Figure~\ref{fig:generation_model_sensitivity} shows clear generator dependence for \textsc{ContraDetect-ZS}. \textsc{ContraDetect-Adapted} improves all 17 source LLMs and sharply compresses this variation. This is notable because ImBD contains only GPT-3.5-Turbo-polished machine texts, yet OpenAI and non-OpenAI generators achieve nearly identical adapted mean AUROC (0.991 versus 0.990). This parity supports cross-provider transfer of the learned human--machine contrast rather than reliance on provider-specific artifacts, with only minor model-level variation remaining.

\paragraph{Cross-Lingual Evaluation.}
Figure~\ref{fig:cross_lingual} evaluates Arabic, Chinese, French, German, Portuguese, Russian, and Spanish using matched human/LLM examples drawn from DetectRL-X, spanning four generators and six domains. Both prompts remain in English, and \textsc{ContraDetect-Adapted} uses only the 500 English ImBD pairs. Even under this language shift, \textsc{ContraDetect-ZS} achieves a macro-AUROC of 0.7385, indicating that its prompt-conditioned authorship signal transfers beyond the prompt language. \textsc{ContraDetect-Adapted} raises the macro-AUROC to 0.9827, improves every language by 0.2047--0.2786, and exceeds 0.98 on six of the seven languages; even the lowest result, on Spanish, is 0.9383. The gains suggest that English adaptation strengthens a human--machine contrast that the multilingual scorer can use across languages.

\begin{table}[t]
    \centering
    \small
    \setlength{\tabcolsep}{4.2pt}
    \renewcommand{\arraystretch}{1.12}
    \begin{tabular*}{\columnwidth}{@{\extracolsep{\fill}}lcccc@{}}
        \toprule
        \textbf{Training variant} & $\boldsymbol{\mathcal{L}_{sep}}$ & $\boldsymbol{\mathcal{L}_{anc}}$ & \textbf{AUROC} & \textbf{TPR@5\%} \\
        \midrule
        Zero-shot (frozen)        & $\times$     & $\times$     & 0.7679 & 0.1845 \\
        Anchor only               & $\times$     & $\checkmark$ & 0.7080 & 0.2377 \\
        Separation only           & $\checkmark$ & $\times$     & 0.9523 & 0.8068 \\
        Full objective            & $\checkmark$ & $\checkmark$ & \textbf{0.9897} & \textbf{0.9684} \\
        \bottomrule
    \end{tabular*}
    \caption{Loss ablation on MIRAGE (macro-AUROC and TPR@5\%). Zero-shot and the 12-epoch full objective are evaluated on full MIRAGE; single-loss rows use three epochs on the fixed ablation subset, where the matched full objective reaches 0.981/0.933 versus 0.952/0.807 for separation only.}
    \label{tab:finetuning_ablation}
\end{table}

\paragraph{External Transfer and Efficiency.}
Under one pooled MIRAGE threshold (187,674 texts), Adapted reaches 0.9900/0.9696 AUROC/TPR@5\%, and 2,000 RAID pairs~\cite{dugan2024raid} reach 0.9978/0.9965. With prefix caching on one RTX~3090, ZS/Adapted achieve 15.26/14.75~texts/s (8.16~GiB)---20\%--24\% faster with 35\% less memory than Binoculars (Supplementary Section~J).

\subsection{Ablation Study}
\label{sec:ablation}

\begin{figure}[t]
    \centering
    \includegraphics[width=\columnwidth]{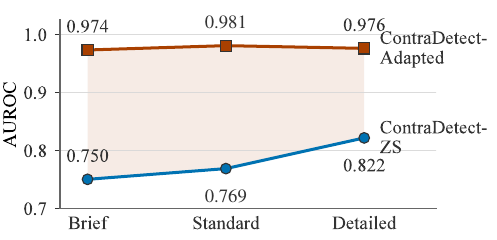}
    \caption{Effect of prompt granularity on MIRAGE macro-AUROC. Each adapted model is trained separately for three epochs with the prompt used at test time.}
    \label{fig:prompt_granularity}
\end{figure}

\paragraph{Prompt Granularity Ablation.}
The \emph{Brief}, \emph{Standard}, and \emph{Detailed} prompt prefixes contain 54, 307, and 469 tokens under the Qwen chat template. Figure~\ref{fig:prompt_granularity} compares them on a fixed subset spanning the six MIRAGE partitions. As the prompts describe writing style in greater detail, zero-shot macro-AUROC rises from 0.750 to 0.769 to 0.822. After adaptation on the same 500 ImBD pairs, the three scores cluster between 0.974 and 0.981, with Standard highest. Supplementary Section~F gives the full prompts and matched results (Table~15). At fixed adapted weights (1,000 pairs/partition), scoring with only $\mathcal{P}^+$ or $\mathcal{P}^-$ yields 0.700/0.305 and 0.872/0.667 AUROC/TPR@5\%, versus 0.989/0.969 for their contrast (Supplementary Section~J).

\paragraph{Fine-Tuning Components.}
Fine-tuning combines two objectives: $\mathcal{L}_{sep}$ enlarges the score gap within human--machine pairs, while $\mathcal{L}_{anc}$ anchors human scores near zero. Table~\ref{tab:finetuning_ablation} compares these objectives using Qwen2.5-3B-Instruct, the Standard prompt, linear weights, and 500 ImBD training pairs. With three training epochs and the same MIRAGE diagnostic subset, anchor only yields 0.708/0.238 macro-AUROC/TPR@5\%, separation only yields 0.952/0.807, and the full objective yields 0.981/0.933 (Supplementary Table~18). Separation supplies the main ranking signal, while adding the anchor improves detection at low false-positive rates as well as overall ranking. Evaluated on full MIRAGE, the 12-epoch primary model reaches 0.9897/0.9684. Supplementary Section~G gives per-partition results.

\section{Related Work}
\label{sec:related_work}

\paragraph{Training-Free Likelihood and Structured Contrasts.}
Decoding leaves statistical artifacts even when generated text appears fluent~\cite{ippolito2020automatic}. Early detectors summarize proxy-model likelihood, entropy, rank, or log-rank~\cite{gehrmann2019gltr,jawahar2020survey}; DetectGPT and Fast-DetectGPT estimate probability curvature~\cite{mitchell2023detectgpt,bao2024fastdetectgpt}, while DNA-GPT uses regenerated continuations and DetectLLM and GPT-who construct rank- or surprisal-derived statistics~\cite{yang2024dnagpt,su2023detectllm,venkatraman2024gptwho}. A second line obtains directional evidence by contrasting language models. Binoculars established this two-model zero-shot paradigm with related observer and performer models~\cite{pmlr-v235-hans24a}; dual-network preference divergence, LAPD, and HAPDA subsequently compare separately parameterized preference, base/aligned, or human/machine model pairs~\cite{chen2026dualnetwork,wu2026alignment,jiang-etal-2026-leveraging}. Recent training-free methods move beyond global summaries through probability-sequence mining, spectral or time--frequency analysis, temperature sensitivity, and late-stage stability~\cite{xu2024training,luo2026specdetect,liu2026wavedetect,ma2026temperature,sun2026settles}. \textsc{ContraDetect} connects the latter two perspectives: rather than structuring a single-context probability stream or contrasting two parameterizations, it forms an ordered, directional likelihood contrast between two task contexts within one shared scorer. It requires neither regeneration nor a second model.

\paragraph{Learned and Task-Aligned Detectors.}
Supervised detectors range from RoBERTa classifiers to systems that expose language-model statistics before learning a decision rule~\cite{liu2019roberta,verma2024ghostbuster}. ImBD aligns a generative scorer with machine-revision style, DetectAnyLLM directly optimizes conditional-probability discrepancy through Direct Discrepancy Learning, and RADAR jointly trains a detector and adversarial paraphraser~\cite{chen2025imitate,fu2025detectanyllm,hu2023radar}. Recent methods target transferable representations: MGT-Prism filters domain-sensitive low frequencies and aligns spectra, ProSSD models projected semantic--structural distributions, and SV-Detect learns layer-wise steering directions followed by a lightweight classifier~\cite{liu2026mgtprism,xiong2026prossd,vishnyakov2026svdetect}. OUTFOX instead supplies labeled and adversarial examples in context for direct prediction~\cite{koike2024outfox}. \textsc{ContraDetect} uses prompting differently: its prompts provide no demonstrations and elicit no class label, but define two tokenwise likelihood contexts. The same RLPD-derived score supports frozen detection and fine-tuning, preserving the evidence decomposition without a classifier head.

\paragraph{Generalization and Machine-Assisted Writing.}
Benchmarks have expanded from generator attribution and cross-domain detection to multilingual, adversarial, and mixed-authorship settings~\cite{uchendu2021turingbench,he2023mgtbench,wang2023m4,li2024mage,macko2023multitude,wang2024semeval,dugan2024raid,wu2024detectrl,wu2026detectrlx}. This literature repeatedly shows that in-domain accuracy does not ensure transfer~\cite{krishna2023paraphrasing,sadasivan2023can,wang2024stumbling}. MixSet studies AI-revised human text and human-revised machine text, while Beemo adds expert-edited model outputs~\cite{zhang2024llmcoauthor,artemova2025beemo}. MIRAGE further crosses DIG and SIG with Generate, Polish, and Rewrite over diverse domains, corpora, and source LLMs~\cite{fu2025detectanyllm}. Adapting only on 500 English ImBD pairs and evaluating on full MIRAGE and seven non-English DetectRL-X subsets directly tests transfer across task, domain, corpus, generator, and language.

\section{Conclusion}
\textsc{ContraDetect} scores the same tokens under two prompts encoding machine- and human-writing priors. The resulting trajectories reveal a distinction that a document average obscures: although the mean response to both classes declines, the gap between them persists at later positions. Emphasizing later tokens through linear weighting substantially improves zero-shot detection over uniform averaging and achieves the strongest low-FPR recall after adaptation, while rectification remains essential in both modes.

On MIRAGE, the frozen scorer leads published training-free baselines in AUROC across all six partitions. Adapting on 500 English ImBD pairs raises macro-AUROC from 0.7679 to 0.9897 and macro-TPR@5\% to 0.9684, while reaching 0.9827 macro-AUROC across seven non-English DetectRL-X languages with unchanged English prompts. Thus, the contrast learned from English transfers across languages without target-language supervision.

\section*{Acknowledgments}
This work was supported by the Sichuan Provincial Natural Science Foundation Project (No.~2025ZNSFSC0508).

\bibliography{references}

\end{document}

\maketitle \raggedbottom

\appendix

This supplement provides the evidence and implementation details needed to interpret and reproduce \textsc{ContraDetect}. Section~A expands the trajectory analysis and validates the score construction. Section~B states the analytical results and their assumptions. Sections~C--E document the protocol, extended MIRAGE results, and backbone transfer. Section~F gives the complete contrastive prompts. Sections~G--I report the objective ablation, multilingual evaluation, and failure analysis. Section~J reports matched-backbone controls, fixed-cohort trajectory statistics, cross-benchmark transfer, and single-GPU inference cost.

\section{Additional RLPD Trajectory Evidence}
\label{sec:appendix_trajectories}

The main paper motivates position-aware aggregation with a recurring pattern: mean Rectified Log-Probability Difference (RLPD) decreases with token position for both classes, but the machine--human gap remains visible later in the sequence. The gap therefore becomes more prominent relative to the shrinking response magnitude. We test how consistently this pattern appears across tasks, domains, languages, prompts, and adaptation settings; we do not assume that every individual curve has the same shape.

\subsection{Trajectory Construction and Aggregation}

For a document $\mathbf{x}=(x_1,\ldots,x_T)$, the RLPD at target-token position $t$ is

\begin{equation}
    d_t(\mathbf{x})
    =
    \left[
    \log p_\theta(x_t\mid \mathcal{P}^{+},\mathbf{x}_{<t})
    -
    \log p_\theta(x_t\mid \mathcal{P}^{-},\mathbf{x}_{<t})
    \right]_{+}.
    \label{eq:appendix_rlpd}
\end{equation}

We average trajectories separately within the human and machine classes; paired membership does not enter the class mean. At position $t$, the average includes only documents that contain an observed target token at that position. A displayed position must retain at least 20 documents per class, which avoids unstable estimates in the sparsely supported tail. For readability, we group adjacent positions into bins of width 5 and average all supported positions in each bin. Shading shows 95\% confidence intervals from 500 document-level bootstrap resamples within each class. Each panel also reports $R_{\mathrm{late}}$, the machine--human gap normalized by the mean class response and averaged over the final displayed third. Section~A.7 defines this quantity formally and gives partition-level values.

The binning and minimum-support rule affect only the visualization. Every document-level score is computed from that document's unbinned RLPD sequence.

\subsection{Reference Pattern across MIRAGE Tasks}

\begin{figure*}[!htbp]
    \centering
    \includegraphics[width=0.86\textwidth]{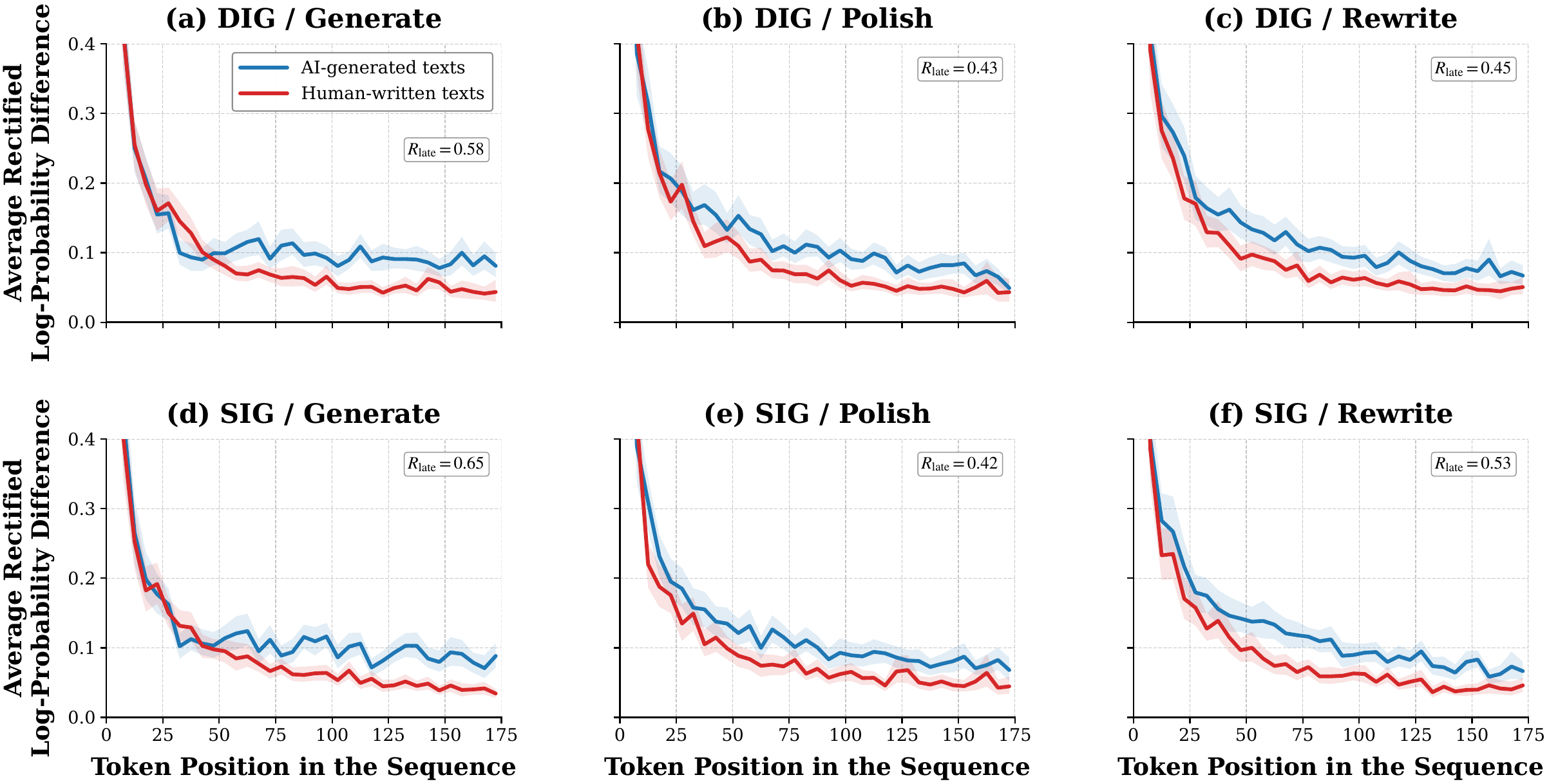}
    \caption{\textbf{Reference RLPD trajectories across MIRAGE tasks.}  Human and machine trajectories are averaged independently within each regime/task partition. All scoring choices are held fixed, so the panels isolate variation associated with the MIRAGE construction and transformation task.  Shading gives 95\% bootstrap intervals and each panel reports the normalized late-region gap.}
    \label{fig:trajectory_overview}
\end{figure*}

Figure~\ref{fig:trajectory_overview} first establishes a reference across the six MIRAGE regime/task partitions. It shows whether the positional pattern extends from direct generation to polishing and rewriting, and whether it persists under both DIG and SIG. Every panel uses the same backbone, Standard prompt pair, and zero-shot score. Because the absolute RLPD scale can change across partitions, the informative quantity is the evolution of the machine--human gap within each panel.

\subsection{Domain-Level Variation}

\begin{figure*}[!htbp]
    \centering
    \includegraphics[width=0.86\textwidth]{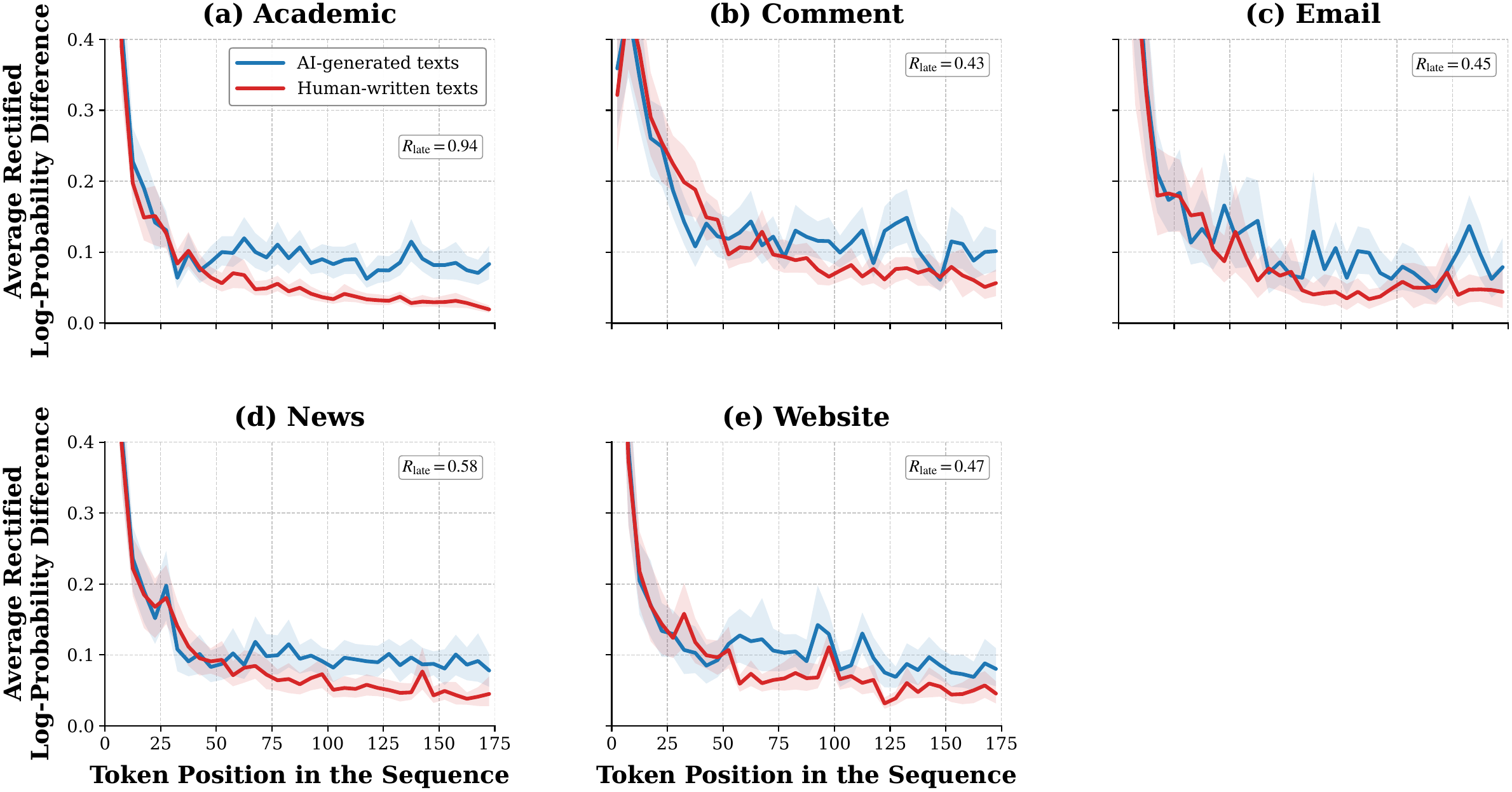}
    \caption{\textbf{RLPD trajectories by source domain.}  The Generate task, scoring backbone, Standard prompt pair, and zero-shot detector are fixed.  Each panel pools generators within one source domain and reports the late-region relative gap in addition to the two class trajectories.}
    \label{fig:trajectory_domains}
\end{figure*}

Figure~\ref{fig:trajectory_domains} fixes the task to Generate and separates the five source domains. Each document belongs to exactly one domain group, and source generators are then pooled within that group. Genre can change both token predictability and the prevalence of the stylistic cues named in the prompts. We therefore compare trajectory shape and class separation within each domain, rather than treating raw RLPD magnitudes as directly comparable across domains.

\subsection{Cross-Lingual Trajectories}

\begin{figure*}[!htbp]
    \centering
    \includegraphics[width=0.86\textwidth]{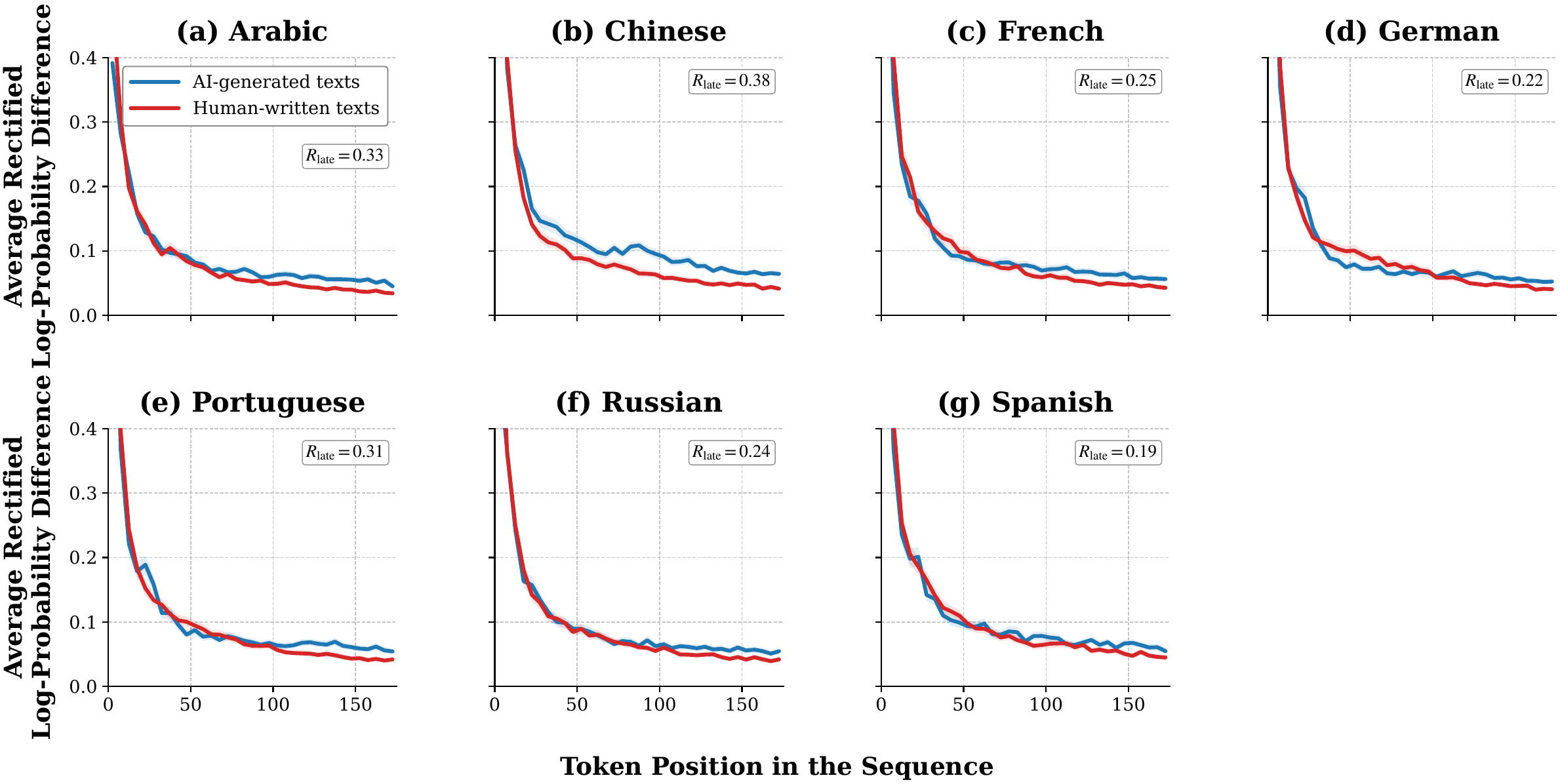}
    \caption{\textbf{Cross-lingual RLPD trajectories on DetectRL-X.}  Curves are estimated independently within language and class.  The plot tests whether later contrastive evidence remains observable across writing systems and tokenization regimes; shaded regions give 95\% bootstrap intervals and $R_{\mathrm{late}}$ summarizes within-language late separation.  Raw position and magnitude comparisons across languages are descriptive rather than semantic alignments.}
    \label{fig:trajectory_languages}
\end{figure*}

Figure~\ref{fig:trajectory_languages} repeats the analysis for the seven non-English DetectRL-X languages. Its purpose is to test whether later contrastive evidence remains visible beyond English, not to align token positions semantically across languages. Because tokenizers encode different amounts of content per token, we interpret only the machine--human comparison within each language and do not assign linguistic meaning to differences in horizontal extent.

\subsection{Prompt Granularity and Trajectory Shape}

\begin{figure*}[!htbp]
    \centering
    \includegraphics[width=0.86\textwidth]{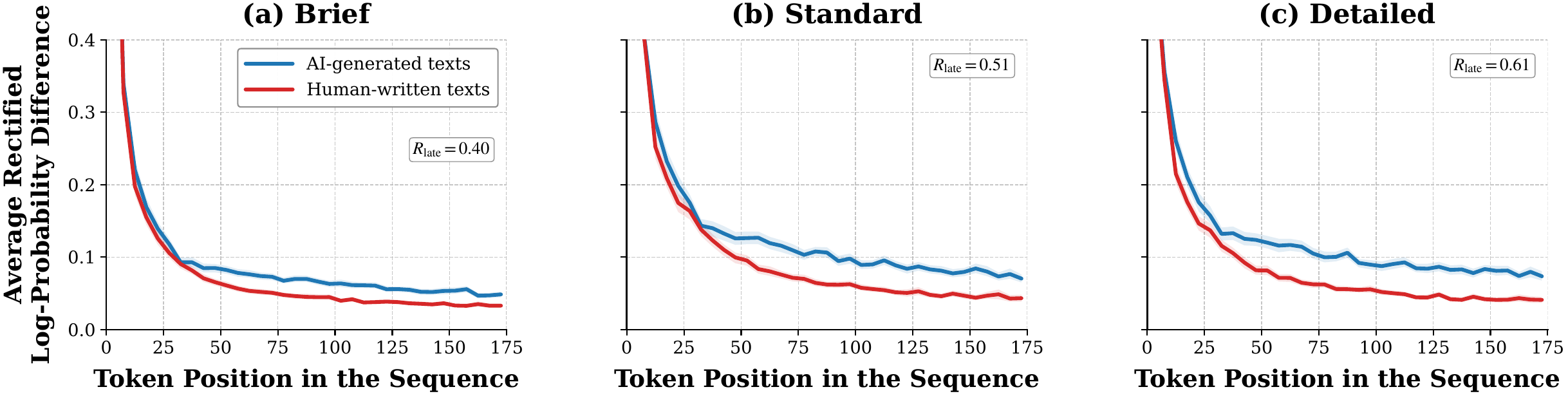}
    \caption{\textbf{Effect of prompt granularity on RLPD trajectories.}  Only the contrastive prompt pair changes across panels.  The comparison separates a stable positional effect from prompt-specific changes in absolute likelihood contrast. Shading gives 95\% bootstrap intervals and each panel reports $R_{\mathrm{late}}$.}
    \label{fig:trajectory_prompts}
\end{figure*}

Figure~\ref{fig:trajectory_prompts} fixes the backbone and evaluation records and changes only the Brief, Standard, or Detailed prompt pair. This isolates whether the positional pattern depends on one verbalization of the authorship prior. Because prompt detail can change both the common response level and the class gap, each panel retains both class trajectories. Section~F reports the corresponding document-level metrics.

\subsection{Effect of Contrastive Adaptation}

\begin{figure*}[!htbp]
    \centering
    \includegraphics[width=0.86\textwidth]{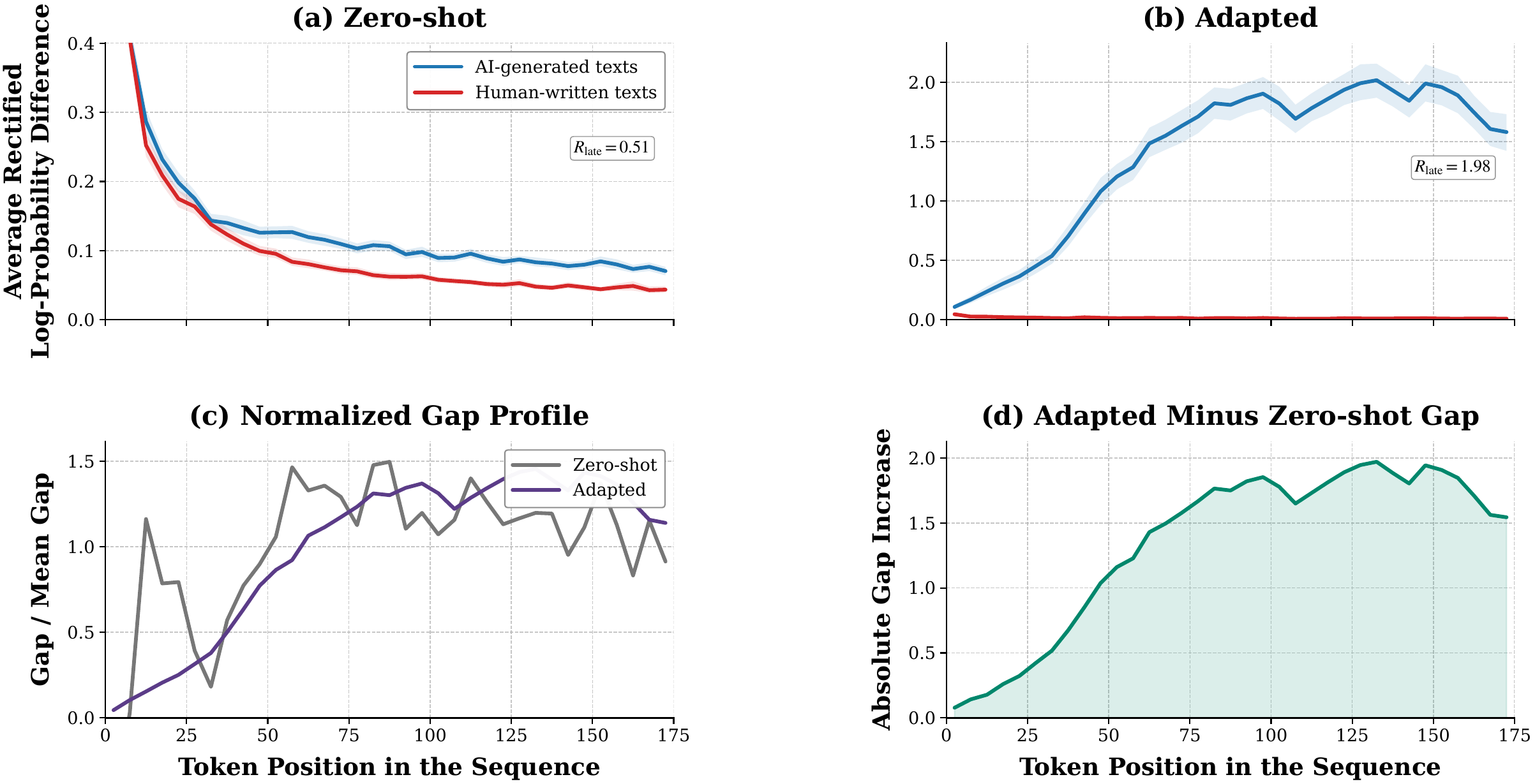}
    \caption{\textbf{RLPD trajectories before and after contrastive adaptation.} Zero-shot and adapted scorers are evaluated on matched records with the Standard prompt pair.  The upper panels retain their natural vertical scales, show 95\% bootstrap intervals, and report $R_{\mathrm{late}}$.  The lower left compares gap profiles normalized by their own mean gap; the lower right reports the absolute adapted-minus-zero-shot gap increase.}
    \label{fig:trajectory_adaptation}
\end{figure*}

Figure~\ref{fig:trajectory_adaptation} compares the pretrained scorer with its adapted counterpart under the Standard prompt. The records, tokenizer, and aggregation rule are identical. Adaptation need not act as a scalar offset: the separation loss can redistribute evidence across positions, while the anchor discourages a common increase in both class scores. We therefore show both class trajectories and the position-wise change in their gap.

\paragraph{Reading the five views together.} The five figures answer different questions. Figure~\ref{fig:trajectory_overview} establishes the reference pattern; Figures~\ref{fig:trajectory_domains} and~\ref{fig:trajectory_languages} test distribution and language shifts; Figure~\ref{fig:trajectory_prompts} isolates prompt wording; and Figure~\ref{fig:trajectory_adaptation} isolates the learned update. We distinguish three types of trajectory change. A \emph{level shift} moves both curves up or down without substantially changing the distance between them. A \emph{separation shift} increases or decreases the gap between the two classes. A \emph{positional redistribution} changes the part of the sequence in which the gap is concentrated. These distinctions connect the plots to the quantitative results while avoiding overinterpretation of minor local fluctuations.

\subsection{Quantifying Persistent Later Evidence}

Visual separation can be affected by the overall response scale.  We therefore report both the absolute class gap

\begin{equation}
    \widehat{\Delta}_t
    = \widehat{\mu}_{\mathrm{ai}}(t)
    - \widehat{\mu}_{\mathrm{hu}}(t)
    \label{eq:absolute_gap}
\end{equation}

and its scale-normalized counterpart

\begin{equation}
    \widehat{R}_t
    =
    \frac{\widehat{\Delta}_t}
    {\frac{1}{2}\left(\widehat{\mu}_{\mathrm{ai}}(t)
    +\widehat{\mu}_{\mathrm{hu}}(t)\right)+\epsilon},
    \label{eq:relative_gap}
\end{equation}

where $\epsilon$ is a fixed numerical-stability constant. We divide each supported trajectory into early, middle, and late thirds and average both quantities within each region. Table~\ref{tab:trajectory_quantitative} reports the results. The absolute and relative gaps answer different questions: the absolute gap may decay, while the relative gap can still grow if the common response decays faster.

\begin{table*}[!htbp]
    \centering
    \small
    \setlength{\tabcolsep}{5.5pt}
    \renewcommand{\arraystretch}{1.12}
    \begin{tabular*}{\textwidth}{@{\extracolsep{\fill}}llcccccc@{}}
        \toprule
        \textbf{Regime} & \textbf{Task}
        & \multicolumn{3}{c}{\textbf{Absolute gap $\widehat{\Delta}$}}
        & \multicolumn{3}{c}{\textbf{Relative gap $\widehat{R}$}} \\
        \cmidrule(lr){3-5}\cmidrule(lr){6-8}
        & & Early & Middle & Late & Early & Middle & Late \\
        \midrule
        DIG & Generate & .0045 & .0403 & .0422 & .022 & .520 & .637 \\
        DIG & Polish   & .0050 & .0336 & .0232 & .021 & .420 & .372 \\
        DIG & Rewrite  & .0252 & .0304 & .0257 & .109 & .392 & .408 \\
        SIG & Generate & .0067 & .0373 & .0415 & .032 & .461 & .616 \\
        SIG & Polish   & .0203 & .0263 & .0246 & .092 & .344 & .397 \\
        SIG & Rewrite  & .0274 & .0337 & .0283 & .119 & .420 & .459 \\
        \bottomrule
    \end{tabular*}
    \caption{\textbf{Quantitative summary of trajectory separation.}  Values average the absolute and scale-normalized machine--human gaps over early, middle, and late relative-position regions.  Each row aggregates one MIRAGE regime/task partition.}
    \label{tab:trajectory_quantitative}
\end{table*}

In five of the six partitions, the late relative gap is at least as large as the middle gap; DIG Polish is the sole exception and still retains a substantial late contrast. The absolute gap is less uniformly monotone and sometimes peaks in the middle. This distinction matches the main-paper claim: later evidence becomes more prominent relative to the decaying common response, but the absolute gap need not increase at every position. Figure~\ref{fig:trajectory_adaptation} further shows that adaptation changes both the scale and the location of separation, with most of the absolute gain appearing after the early region.

\FloatBarrier
\twocolumn[{
\begin{@twocolumnfalse}
\begin{minipage}{\textwidth}
    \subsection{Main Construction Ablation: Position and Rectification}
    \begin{minipage}[t]{0.485\textwidth}
\noindent We isolate the two operations that turn the prompt-conditioned contrast into the ContraDetect score. Panel~A holds the rectified evidence $[\ell_t]_+$ fixed and compares uniform, square-root, tail-only, and linear weights.
    \end{minipage}\hfill
    \begin{minipage}[t]{0.485\textwidth}
\noindent Panel~B holds linear weights fixed and varies only the token evidence: the signed contrast $\ell_t$ or the rectified contrast $[\ell_t]_+$.  Every score is reconstructed from the same archived token log probabilities; the evaluation records, prompts, backbone, and fitted checkpoint are unchanged across rows.  Thus, no additional model inference is required.
    \end{minipage}
    \vspace{7pt}

    \centering
    \small
    \setlength{\tabcolsep}{4.8pt}
    \renewcommand{\arraystretch}{1.12}
    \begin{tabular*}{\textwidth}{@{\extracolsep{\fill}}llcccccc@{}}
        \toprule
        \textbf{Component} & \textbf{Variant} & \textbf{Token evidence} & \textbf{Weight}
        & \multicolumn{2}{c}{\textbf{ContraDetect-ZS}}
        & \multicolumn{2}{c}{\textbf{ContraDetect-Adapted}} \\
        \cmidrule(lr){5-6}\cmidrule(lr){7-8}
        & & & & AUROC & TPR@5\% & AUROC & TPR@5\% \\
        \midrule
        \multirow{4}{*}{Position}
        & Uniform            & $[\ell_t]_+$ & $1$ & .691 & .137 & .987 & .960 \\
        & Square-root        & $[\ell_t]_+$ & $\sqrt{t}$ & .750 & .165 & .989 & .967 \\
        & Tail-only          & $[\ell_t]_+$ & $\mathbf{1}[t/T>.5]$
            & \textbf{.781} & \textbf{.227} & .988 & .965 \\
        & Linear (full)      & $[\ell_t]_+$ & $t$ & .770 & .181
            & \textbf{.989} & \textbf{.969} \\
        \midrule
        \multirow{2}{*}{Evidence}
        & Signed             & $\ell_t$ & $t$ & .511 & .106 & .896 & .874 \\
        & Rectified (full)   & $[\ell_t]_+$ & $t$
            & \textbf{.770} & \textbf{.181} & \textbf{.989} & \textbf{.969} \\
        \bottomrule
    \end{tabular*}
    \captionof{table}{\textbf{Main ablation of the ContraDetect score construction.} Metrics are macro-averaged over a fixed stratified subset of 1,000 pairs per MIRAGE regime/task partition. Panel~A changes only positional weighting; Panel~B changes only rectification. Linear (full) and Rectified (full) are the same complete score, repeated as the common reference for the two controlled comparisons. Per-partition metrics and per-document scores are retained in the artifact.}
    \label{tab:weighting_ablation}
\end{minipage}
\end{@twocolumnfalse}
}]

With the frozen scorer, uniform averaging is weakest: linear weighting raises macro-AUROC from .691 to .770, while a hard tail mask reaches .781. The tail-only result confirms the value of later evidence, but it requires an arbitrary boundary. After adaptation, all four profiles yield similar AUROC (.987--.989), and linear weighting gives the highest TPR@5\% (.969). We therefore use linear weighting as a simple boundary-free default.

Rectification produces the larger and more consistent change. Replacing $[\ell_t]_+$ with the signed contrast lowers macro-AUROC from .770 to .511 for the frozen scorer and from .989 to .896 after adaptation; TPR@5\% drops from .181 to .106 and from .969 to .874. Thus, negative prompt contrasts cannot safely cancel positive machine-oriented evidence as if they were symmetric human evidence. The one-sided statistic matters both before and after adaptation, consistent with the directional interpretation in Section~B.

\section{Analytical Details}
\label{sec:appendix_analysis}

\subsection{Prompt-Conditioned Likelihood-Ratio Decomposition}

Define the signed token contrast

\begin{equation}
    \ell_t
    = \log p_\theta(x_t\mid\mathcal{P}^{+},\mathbf{x}_{<t})
    - \log p_\theta(x_t\mid\mathcal{P}^{-},\mathbf{x}_{<t}).
    \label{eq:appendix_signed_contrast}
\end{equation}

By autoregressive factorization,

\begin{align}
    \sum_{t=1}^{T}\ell_t
    &= \sum_{t=1}^{T}\log p_\theta
       (x_t\mid\mathcal{P}^{+},\mathbf{x}_{<t}) \notag\\
    &\quad-\sum_{t=1}^{T}\log p_\theta
       (x_t\mid\mathcal{P}^{-},\mathbf{x}_{<t}) \\
    &= \log p_\theta(\mathbf{x}\mid\mathcal{P}^{+})
       -\log p_\theta(\mathbf{x}\mid\mathcal{P}^{-}) \\
    &= \log\frac{p_\theta(\mathbf{x}\mid\mathcal{P}^{+})}
                    {p_\theta(\mathbf{x}\mid\mathcal{P}^{-})}.
    \label{eq:appendix_sequence_ratio}
\end{align}

Thus the signed trajectory is an exact additive decomposition of a prompt-conditioned sequence log-likelihood ratio.  The two terms share the same model parameters; only the task context changes.  An additive token-difficulty component that is identical under both contexts cancels before aggregation.  Because the prompts act as task contexts rather than fitted class-conditional distributions, this ratio represents directional prompt evidence rather than calibrated posterior odds.

ContraDetect uses $d_t=[\ell_t]_+$ rather than $\ell_t$.  Rectification makes the statistic one-sided: machine-oriented evidence is retained while neutral or human-oriented evidence is clipped to zero.  Consequently, $\sum_t d_t \neq [\sum_t\ell_t]_+$ in general.  The exact likelihood-ratio identity applies to the signed trajectory; rectification deliberately changes the decision statistic by preventing cancellation between positions.

\subsection{Fisher Separation and the Unconstrained Direction}

Condition on a fixed observed length $T$.  Let

\begin{equation}
    \boldsymbol{\Delta}
    = \mathbb{E}[\mathbf{d}\mid y=\mathrm{ai}]
    - \mathbb{E}[\mathbf{d}\mid y=\mathrm{hu}],
\end{equation}

and let $\boldsymbol{\Sigma}$ be the pooled within-class covariance of the RLPD vector. Following Fisher's linear-discriminant construction~\cite{fisher1936use}, for a nonzero aggregation vector $\mathbf{w}$ the scale-invariant Fisher criterion is

\begin{equation}
    \mathcal{F}(\mathbf{w})
    = \frac{(\mathbf{w}^{\top}\boldsymbol{\Delta})^2}
           {\mathbf{w}^{\top}\boldsymbol{\Sigma}\mathbf{w}}.
    \label{eq:appendix_fisher}
\end{equation}

\paragraph{Proposition 1.} If $\boldsymbol{\Sigma}$ is positive definite and $\boldsymbol{\Delta}\neq\mathbf{0}$, every unconstrained maximizer of Equation~\eqref{eq:appendix_fisher} is proportional to $\boldsymbol{\Sigma}^{-1}\boldsymbol{\Delta}$.

\paragraph{Proof.} Let $\mathbf{v}=\boldsymbol{\Sigma}^{1/2}\mathbf{w}$ and $\mathbf{a}=\boldsymbol{\Sigma}^{-1/2}\boldsymbol{\Delta}$.  Then

\begin{equation}
    \mathcal{F}(\mathbf{w})
    = \frac{(\mathbf{v}^{\top}\mathbf{a})^2}{\mathbf{v}^{\top}\mathbf{v}}
    \leq \mathbf{a}^{\top}\mathbf{a}
    = \boldsymbol{\Delta}^{\top}\boldsymbol{\Sigma}^{-1}\boldsymbol{\Delta},
\end{equation}

where the inequality is Cauchy--Schwarz.  Equality holds if and only if $\mathbf{v}\propto\mathbf{a}$, which is equivalent to $\mathbf{w}\propto\boldsymbol{\Sigma}^{-1}\boldsymbol{\Delta}$. \hfill$\square$

This result is an analytical design target rather than the estimator used by the training-free detector.  Estimating the direction requires labeled mean and covariance statistics, and the unconstrained solution can include negative or non-monotone weights.  Both properties conflict with the intended parameter-free, one-sided detector.

\subsection{Diagonal Approximation and Linear Surrogate}

Under a diagonal approximation $\boldsymbol{\Sigma}=\mathrm{diag}(\sigma_1^2,\ldots,\sigma_T^2)$, the Fisher direction reduces to

\begin{equation}
    w_t^{\star}\propto \frac{\Delta_t}{\sigma_t^2}.
    \label{eq:appendix_diagonal_fisher}
\end{equation}

Persistent later evidence suggests that the discriminative ratio in Equation~\eqref{eq:appendix_diagonal_fisher} often increases with relative position. The minimal monotone first-order surrogate for that increasing component is $w_t=t$. Normalizing over the observed length gives

\begin{equation}
    \alpha_t=\frac{t}{\sum_{j=1}^{T}j}
    =\frac{2t}{T(T+1)},
    \qquad
    C_{\mathrm{linear}}(\mathbf{x})
    =\sum_{t=1}^{T}\alpha_t d_t.
    \label{eq:appendix_linear_score}
\end{equation}

The normalization has three useful consequences.  First, the score remains a convex average of nonnegative token evidence.  Second, multiplying all raw weights by a positive constant does not change the score.  Third, documents of different lengths are not compared through an unnormalized sum whose scale grows mechanically with $T$.  The construction does not make scores length-invariant: token distributions, available contexts, and the relative allocation of evidence can still depend on length, as examined empirically in the main paper and Section~D.

Linear weighting serves as a parameter-free surrogate under a broadly increasing discriminative profile; its assumptions can break down under strong token covariance, non-monotone class gaps, prompt mismatch, or early-concentrated evidence, motivating the empirical profile comparison in Table~\ref{tab:weighting_ablation}.

\subsection{Pairwise Separation Loss}

For an aligned machine--human pair, write $g=\hat C_{\mathrm{ai}}-\hat C_{\mathrm{hu}}$.  The separation loss is

\begin{equation}
    \mathcal{L}_{\mathrm{sep}}(g)=\max(0,\delta-g),
    \qquad \delta>0.
\end{equation}

\paragraph{Proposition 2.} The normalized hinge loss upper-bounds the paired ranking error:

\begin{equation}
    \mathbf{1}\{\hat C_{\mathrm{ai}}\leq\hat C_{\mathrm{hu}}\}
    \leq \frac{\mathcal{L}_{\mathrm{sep}}}{\delta}.
    \label{eq:appendix_ranking_bound}
\end{equation}

\paragraph{Proof.} If $g>0$, the indicator is zero and the inequality holds.  If $g\leq0$, then $\mathcal{L}_{\mathrm{sep}}=\delta-g\geq\delta$, so the right-hand side is at least one. \hfill$\square$

This bound holds with respect to the scalar score gap and clarifies why minimizing the hinge loss directly controls pairwise misordering.

\subsection{Paired Nuisance Cancellation}

The ImBD adaptation examples align a human document with a machine revision of the same underlying content.  A simple paired-effects decomposition writes

\begin{equation}
    \hat C_{i,y}=b_i+s_y+\varepsilon_{i,y},
\end{equation}

where $b_i$ is a content-specific effect shared by pair $i$, $s_y$ is an authorship effect, and $\varepsilon_{i,y}$ is residual variation.  The pairwise gap is

\begin{equation}
    \hat C_{i,\mathrm{ai}}-\hat C_{i,\mathrm{hu}}
    =s_{\mathrm{ai}}-s_{\mathrm{hu}}
     +\varepsilon_{i,\mathrm{ai}}-\varepsilon_{i,\mathrm{hu}},
\end{equation}

so the shared content term cancels.  Under this interpretive decomposition, optimizing a paired margin reduces sensitivity to document topic compared with an unpaired class loss.

\subsection{Why the Human Anchor Is Needed}

The separation loss depends only on the difference between the two scores.  For any constant $a$,

\begin{equation}
    (\hat C_{\mathrm{ai}}+a)-(\hat C_{\mathrm{hu}}+a)
    =\hat C_{\mathrm{ai}}-\hat C_{\mathrm{hu}},
\end{equation}

and therefore the separation objective alone cannot identify the score origin.  RLPD and the aggregation weights are nonnegative, so $\hat C_{\mathrm{hu}}\geq0$.  The anchor

\begin{equation}
    \mathcal{L}_{\mathrm{anc}}=\hat C_{\mathrm{hu}}
\end{equation}

selects a low human reference among otherwise equivalent common shifts.  Combining the two terms yields

\begin{equation}
    \mathcal{L}_{\mathrm{total}}
    =\mathcal{L}_{\mathrm{sep}}
    +\lambda_{\mathrm{anc}}\mathcal{L}_{\mathrm{anc}},
    \label{eq:appendix_total_loss}
\end{equation}

where the reported configuration uses the fixed coefficient documented in Section~C.  Section~G isolates the empirical contributions of the separation and anchor terms.

\subsection{Scope of the Analytical Claims}

Table~\ref{tab:claim_scope} summarizes the assumptions and scope of each analytical statement, distinguishing exact identities and conditional propositions from empirical design motivation.

\begin{table*}[t]
    \centering
    \small
    \renewcommand{\arraystretch}{1.10}
    \begin{tabularx}{\textwidth}{@{}l X X@{}}
        \toprule
        \textbf{Statement} & \textbf{Assumptions or restrictions} & \textbf{Status} \\
        \midrule
        Sequence likelihood-ratio decomposition
        & The two contexts score the same observed target-token sequence with the same
        autoregressive scorer.
        & Exact identity. \\
        Fisher direction $\mathbf{w}\propto\boldsymbol{\Sigma}^{-1}\boldsymbol{\Delta}$
        & Length $T$ is fixed; $\boldsymbol{\Sigma}$ is positive definite;
        $\boldsymbol{\Delta}\neq\mathbf{0}$; weights are otherwise unconstrained.
        & Exact conditional optimum. \\
        Diagonal signal-to-noise profile
        & Within-class covariance is approximated as diagonal.
        & Exact under the approximation; empirical diagnostic otherwise. \\
        Linear later-position weighting
        & The relative signal-to-noise profile is broadly nondecreasing and a smooth,
        nonnegative, boundary-free surrogate is desired.
        & Design motivation, not an optimality theorem. \\
        Pairwise nuisance cancellation
        & Paired scores admit an additive shared-content term plus class-specific and
        residual terms.
        & Exact within the stated interpretive model. \\
        Anchor shift behavior
        & RLPD scores and aggregation weights are nonnegative; a common score shift is
        considered.
        & Exact algebraic property. \\
        \bottomrule
    \end{tabularx}
    \caption{\textbf{Assumptions and scope of the analytical statements.}  Empirical support for the trajectory premise and each design component is given in Sections~A, D, and G.}
    \label{tab:claim_scope}
\end{table*}

\section{Datasets, Metrics, and Reproducibility Details}
\label{sec:appendix_protocol}

\subsection{Dataset Roles}

Adaptation and target evaluation use separate resources. ContraDetect-Adapted is trained on paired examples from ImBD~\cite{chen2025imitate}. MIRAGE is the primary English benchmark and varies generation regime, revision task, domain, source corpus, and source model~\cite{fu2025detectanyllm}. DetectRL-X evaluates multilingual transfer~\cite{wu2026detectrlx}. Table~\ref{tab:dataset_roles} summarizes these roles.

\begin{table}[htbp]
    \centering
    \small
    \renewcommand{\arraystretch}{1.12}
    \begin{tabularx}{\linewidth}{@{}l l X@{}}
        \toprule
        \textbf{Dataset} & \textbf{Role} & \textbf{Coverage} \\
        \midrule
        ImBD & Adaptation & Paired human text and machine revision \\
        MIRAGE & Primary evaluation & DIG/SIG $\times$ Generate/Polish/Rewrite \\
        DetectRL-X & Cross-lingual evaluation & Seven non-English languages, multiple domains and generators \\
        \bottomrule
    \end{tabularx}
    \caption{\textbf{Dataset roles.}  Adaptation and target evaluation use disjoint resources.  Every controlled comparison in this supplement holds record identities and class composition fixed across the variants being compared.}
    \label{tab:dataset_roles}
\end{table}

\paragraph{MIRAGE.} MIRAGE crosses Disjoint-Input Generation (DIG) and Shared-Input Generation (SIG) with Generate, Polish, and Rewrite. Generate contains direct model outputs; Polish and Rewrite apply two degrees of machine-assisted revision. The main-paper evaluation uses all 93,837 released pairs. DIG contains 16,411 Generate, 14,776 Polish, and 15,735 Rewrite pairs; SIG contains 16,388, 14,776, and 15,751 pairs. The benchmark spans five domains, ten source corpora, and 17 source generators. Record-intensive supplementary comparisons use fixed stratified manifests. Within each comparison, document identifiers, labels, class balance, and row order remain identical across methods.

\paragraph{ImBD.} Adaptation uses the 500 ImBD human--machine pairs specified in the main paper. Each pair aligns a human document with a machine-polished version of the same source. The objective never uses MIRAGE or DetectRL-X labels. The artifact stores the fixed training list and its checksum.

\paragraph{DetectRL-X.} The multilingual evaluation covers Arabic, Chinese, French, German, Portuguese, Russian, and Spanish. We use the English prompts without translation, and no target-language document enters adaptation. Stratification preserves coverage across available domains and generators. Metrics are computed within language and then averaged without weights, preventing languages with different score scales from receiving implicit weight through pooling.

\paragraph{Text integrity.} The loader removes surrounding whitespace and rejects empty records, but does not normalize Unicode, rewrite internal whitespace, or remove zero-width characters. The audit records how many texts contain U+200B and how many reach the target-token limit. We compute SHA-256 hashes both before and after surrounding-whitespace removal. Neither form reveals an exact overlap between the 500-pair ImBD set and MIRAGE or DetectRL-X. This audit detects exact duplicates, not semantic near-duplicates or shared provenance.

\paragraph{Availability and provenance.} No new dataset is introduced.  ImBD, MIRAGE, and DetectRL-X are drawn from their publicly released sources, cited above.  The artifact retains the upstream dataset identifier, source URL, released license or terms file, retrieval metadata, and a SHA-256 digest for every immutable input used by the pipeline.  These records make the exact local copy distinguishable from later upstream revisions.

\subsection{Inference Procedure}

Each document is scored twice: once under the machine-oriented prompt and once under the human-oriented prompt. The prompts provide context but contribute no scored tokens. We contrast only the log probabilities assigned to the observed target text. The first target token is conditioned on the complete prompted prefix, and each later token is also conditioned on the preceding target tokens.

\begin{tcolorbox}[
    colback=gray!4!white,
    colframe=gray!70!black,
    title=Algorithm S1: ContraDetect scoring for one document,
    breakable]
\small
\textbf{Input:} text $\mathbf{x}$, scorer $p_\theta$, prompts
$\mathcal{P}^{+},\mathcal{P}^{-}$, maximum target length $T_{\max}$.\\
\textbf{Output:} document score $C(\mathbf{x})$.
\begin{enumerate}
    \item Tokenize the target text with the scorer tokenizer and retain at most the first $T_{\max}$ target tokens.
    \item Construct two inputs using the scorer's chat template: one with $\mathcal{P}^{+}$ and one with $\mathcal{P}^{-}$.
    \item Run the same scorer under both contexts and gather the log probability of every observed target token.
    \item Compute $d_t=[\log p_\theta(x_t\mid\mathcal{P}^{+},\mathbf{x}_{<t})- \log p_\theta(x_t\mid\mathcal{P}^{-},\mathbf{x}_{<t})]_+$.
    \item Return $C(\mathbf{x})=\sum_{t=1}^{T}t d_t/\sum_{t=1}^{T}t$.
\end{enumerate}
\end{tcolorbox}

The target-text limit is 1,024 scorer-tokenizer tokens, and truncation retains the beginning of the document. Prompt tokens do not consume this target budget. Prompt, chat-control, and padding positions are masked from the score. Because both passes use the same target tokens, their log probabilities remain aligned position by position.

\subsection{Evaluation Metrics}

Higher scores indicate stronger evidence of machine authorship. AUROC measures ranking over all thresholds and is our primary threshold-free metric. TPR@5\% is the largest empirical true-positive rate among ROC operating points with false-positive rate at most $0.05$~\cite{fawcett2006introduction}.

Balanced accuracy is

\begin{equation}
    \mathrm{BAcc}=\frac{1}{2}\left(
    \frac{\mathrm{TP}}{\mathrm{TP}+\mathrm{FN}}
    +\frac{\mathrm{TN}}{\mathrm{TN}+\mathrm{FP}}
    \right),
\end{equation}

and Matthews correlation coefficient is~\cite{matthews1975comparison}

\begin{equation}
    \begin{aligned}
    \mathrm{MCC}
    &=\frac{\mathrm{TP}\,\mathrm{TN}-\mathrm{FP}\,\mathrm{FN}}
    {\sqrt{(\mathrm{TP}+\mathrm{FP})(\mathrm{TP}+\mathrm{FN})}}\\
    &\quad\times\frac{1}{\sqrt{(\mathrm{TN}+\mathrm{FP})(\mathrm{TN}+\mathrm{FN})}}.
    \end{aligned}
\end{equation}

For BAcc and MCC, we maximize Youden's $J=\mathrm{TPR}-\mathrm{FPR}$ within each evaluation partition. These values describe separability at a partition-specific operating point, not performance under one global deployment threshold. Macro results are unweighted means of metrics computed first within the six MIRAGE partitions or the seven non-English language partitions.

\subsection{Fine-Tuning Configuration}

LoRA fine-tuning updates the causal scorer while leaving the prompt contrast, rectification, and linear aggregation unchanged. Each batch contains aligned human--machine pairs; the loss is averaged over pairs before gradient accumulation. Table~\ref{tab:training_config} gives the complete configuration of the primary adapted model.

\begin{table*}[t]
    \centering
    \small
    \renewcommand{\arraystretch}{1.12}
    \begin{tabular*}{\textwidth}{@{\extracolsep{\fill}}llll@{}}
        \toprule
        \textbf{Setting} & \textbf{Value} & \textbf{Setting} & \textbf{Value} \\
        \midrule
        Base model & Qwen2.5-3B-Instruct & Prompt & Standard \\
        Optimizer & AdamW & Learning rate & $5\!\times\!10^{-6}$ \\
        AdamW $\beta_1,\beta_2$ & 0.9, 0.999 & AdamW $\epsilon$ & $10^{-8}$ \\
        Weight decay & 0.01 & LR schedule / warmup & constant / none \\
        Training epochs & 12 & Margin $\delta$ & 0.5 \\
        Anchor coefficient & 1.0 & Max. target tokens & 1,024 \\
        LoRA rank & 64 & LoRA $\alpha$ & 128 \\
        LoRA dropout / bias & 0.05 / none & LoRA target modules & all projection layers \\
        Pair batch/GPU & 1 & Gradient accumulation & 8 \\
        Effective pair batch & 32 & Precision & FP16 \\
        Gradient checkpointing & enabled & Gradient-norm cap & 1.0 \\
        Random seed & 42 & Data-loader workers & 0 \\
        Trainable parameters & 119,734,272 & Total parameters & 3,205,672,960 \\
        \bottomrule
    \end{tabular*}
    \caption{\textbf{Fine-tuning hyperparameters for ContraDetect-Adapted.}}
    \label{tab:training_config}
\end{table*}

The LoRA target set is \texttt{q\_proj}, \texttt{k\_proj}, \texttt{v\_proj}, \texttt{o\_proj}, \texttt{gate\_proj}, \texttt{up\_proj}, and \texttt{down\_proj}.  The reported 12-epoch checkpoint retains the same optimization settings throughout training.

\subsection{Development Choices and Selection Protocol}

The primary configuration is fixed before evaluation on MIRAGE and DetectRL-X, without hyperparameter sweeps on target labels. Table~\ref{tab:development_choices} summarizes each fixed setting and its rationale; the prompt, weighting, objective, and backbone studies are independent controlled analyses.

\begin{table*}[t]
    \centering
    \small
    \renewcommand{\arraystretch}{1.10}
    \begin{tabularx}{\textwidth}{@{}l l X@{}}
        \toprule
        \textbf{Choice} & \textbf{Primary setting} & \textbf{Rationale} \\
        \midrule
        Primary prompt & Standard & Pre-specified task formulation; Brief and
        Detailed serve as sensitivity controls. \\
        Target-token cap & 1,024 & Fixed compute and context budget shared across
        training and evaluation. \\
        Position profile & Linear & Boundary-free monotone profile motivated by
        persistent later evidence; alternative profiles are tested separately. \\
        Learning rate & $5\times10^{-6}$ & Fixed low-rate LoRA update. \\
        Margin / anchor weight & 0.5 / 1.0 & Fixed separation scale with
        equal objective weighting. \\
        LoRA rank / $\alpha$ / dropout & 64 / 128 / 0.05 & Fixed
        parameter-efficient adaptation configuration. \\
        Primary epoch budget & 12 epochs & Pre-specified reporting endpoint; all
        intermediate checkpoints (epochs 1--12) are audited in
        Figure~\ref{fig:checkpoint_convergence}. \\
        \bottomrule
    \end{tabularx}
    \caption{\textbf{Primary configuration and selection protocol.} Settings are fixed prior to target-benchmark evaluation rather than tuned on MIRAGE or DetectRL-X.}
    \label{tab:development_choices}
\end{table*}

\subsection{Checkpoint-Wise Convergence and Selection Audit}
\label{sec:checkpoint_audit}

Training loss alone neither shows when detection quality saturates nor rules out post-hoc checkpoint selection. We therefore evaluate the frozen scorer (epoch 0) and every archived adapter from epochs 1--12 on the same MIRAGE diagnostic manifest. Prompt, target-token cap, record order, partitions, score aggregation, and metric code are fixed throughout. The identity audit confirms identical ordered records and no unresolved inference errors at every checkpoint. Loss is averaged over optimizer updates within each epoch; AUROC and TPR are unweighted macro averages over the six MIRAGE partitions.

\begin{figure*}[t]
    \centering
    \includegraphics[width=0.94\textwidth]{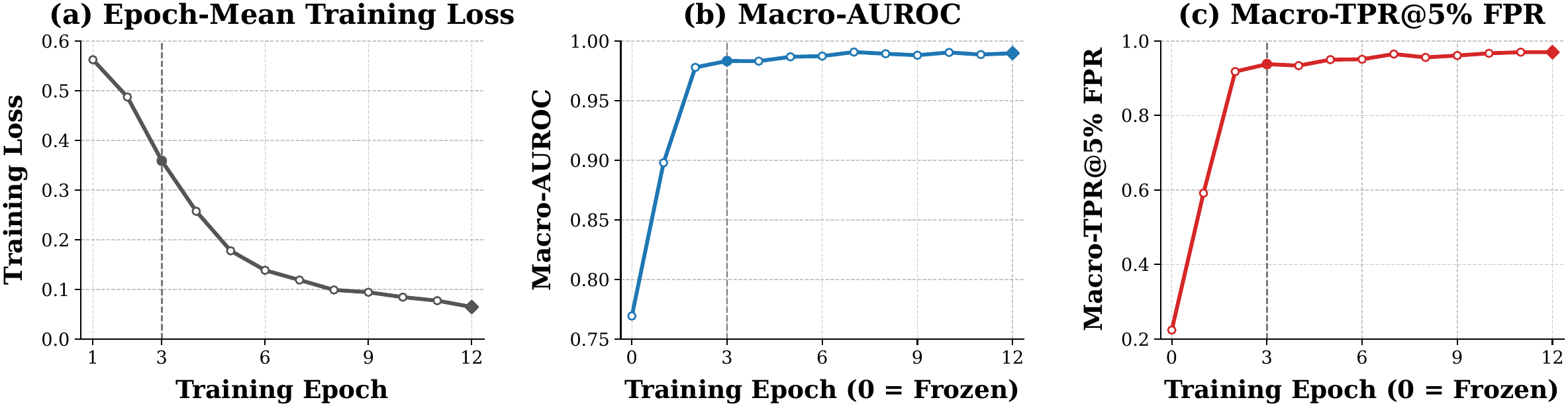}
    \vspace{-0.25em}

    \small
    \setlength{\tabcolsep}{4.0pt}
    \renewcommand{\arraystretch}{1.05}
    \begin{tabular*}{0.94\textwidth}{@{\extracolsep{\fill}}rccc rccc@{}}
        \toprule
        \textbf{Epoch} & \textbf{Loss} & \textbf{AUROC} & \textbf{TPR@5\%}
        & \textbf{Epoch} & \textbf{Loss} & \textbf{AUROC} & \textbf{TPR@5\%} \\
        \midrule
        0 & --    & .769 & .224 & 7  & .119 & .991 & .965 \\
        1 & .562  & .898 & .592 & 8  & .099 & .989 & .956 \\
        2 & .487  & .978 & .918 & 9  & .094 & .988 & .961 \\
        3 & .359  & .983 & .938 & 10 & .084 & .990 & .967 \\
        4 & .257  & .983 & .934 & 11 & .077 & .989 & .970 \\
        5 & .178  & .987 & .950 & 12 & .064 & .990 & .970 \\
        6 & .138  & .987 & .951 &    &      &      &      \\
        \bottomrule
    \end{tabular*}
    \caption{\textbf{Complete checkpoint-wise optimization and ranking audit.} Epoch 0 is the frozen scorer and has no training loss.  Every marker is evaluated on the same ordered diagnostic records; values in the table are rounded to three decimals.  The dashed line marks the common three-epoch budget used in controlled adaptation ablations, while diamonds mark the pre-specified 12-epoch primary endpoint.}
    \label{fig:checkpoint_convergence}
\end{figure*}

The trace reaches a practical ranking plateau early. At epoch 3, macro-AUROC/TPR@5\% is .9832/.9379, compared with .9898/.9700 at the pre-specified epoch-12 endpoint. Relative to the frozen scorer, epoch 3 captures 97.0\% of the final net AUROC gain and 95.7\% of the final net TPR gain. Later checkpoints fluctuate within a narrow band instead of showing one isolated favorable spike: from epochs 3--12, AUROC ranges from .9831 to .9907 and TPR from .9339 to .9700.

The objective still decreases from .3588 at epoch 3 to .0645 at epoch 12, an 82.0\% reduction. We therefore call epoch 3 a \emph{practical ranking plateau}, not complete optimization convergence. Epoch 12 was the pre-specified endpoint for the primary model; we apply neither early stopping nor best-epoch selection. Controlled prompt, objective, and backbone ablations use the same shorter budget for equal optimization exposure and no per-variant checkpoint tuning.

\subsection{Backbone and Compute Details}

The primary scorer is Qwen2.5-3B-Instruct.  Backbone experiments additionally use Qwen2.5-0.5B-Instruct, Qwen2.5-7B-Instruct, Llama-3.2-3B-Instruct, and Phi-3.5-mini-instruct.  Every model uses its own released tokenizer and chat template; the semantic prompt content is unchanged.  The 1,024-token limit is therefore measured in model-specific tokens.  Precision and sharding choices are recorded per run rather than inferred from model size.

\begin{table*}[t]
    \centering
    \small
    \renewcommand{\arraystretch}{1.12}
    \begin{tabular*}{\textwidth}{@{\extracolsep{\fill}}lcccc@{}}
        \toprule
        \textbf{Experiment} & \textbf{Train/eval GPUs} & \textbf{Precision}
        & \textbf{Training time/epoch} & \textbf{Checkpoint budget} \\
        \midrule
        Primary model & 4/8 & FP16 & 2.4 min & 12 epochs \\
        Prompt ablation & 4/8 & FP16 & 1.3--3.2 min & 3 epochs \\
        Objective ablation & 4/8 & FP16 & 2.4 min & 3 epochs \\
        Backbone ablation & 4/8 & FP16/BF16 & 0.8--10.7 min & 3 epochs \\
        DetectRL-X & ---/8 & FP16 & reused checkpoint & zero-shot transfer \\
        \bottomrule
    \end{tabular*}
    \caption{\textbf{Compute summary on NVIDIA RTX 3090 GPUs.}  Training time includes per-epoch checkpoint writing.  The range in the backbone row reflects model scale; detailed per-backbone throughput is reported in Section~E.}
    \label{tab:compute_summary}
\end{table*}

All distributed runs assign disjoint row-index ranges to workers and restore the original order before metric computation. Validation requires unique indices, aligned identifiers and labels, finite scores, complete coverage, and no unresolved inference errors. Input lists, run configurations, model revisions, and outputs are accompanied by SHA-256 checksums.

Experiments run on NVIDIA GeForce RTX 3090 GPUs (24~GB memory each), with one Docker worker per assigned GPU (four GPUs for training and up to eight GPUs for deterministic sharded evaluation). The container uses PyTorch 2.6.0, CUDA 12.6, cuDNN 9, Python 3.11.11, Transformers 4.53.2, Tokenizers 0.21.2, PEFT 0.16.0, Accelerate 1.8.1, and scikit-learn 1.7.1 on Linux 5.15 (x86-64, glibc 2.35). The host has two Intel Xeon Gold 6161 processors (44 physical cores, 88 hardware threads) and 251~GiB RAM. The artifact stores the container image, dependency lock, per-worker elapsed times, and peak GPU-memory allocation.

\subsection{Direct-Comparator Configurations}

Published baseline entries retain the configurations in their cited evaluations. For the two comparators evaluated locally in the main paper, we use the following fixed settings so that model family and scale are controlled.

\paragraph{Binoculars.} The observer is Qwen2.5-3B Base and the performer is Qwen2.5-3B-Instruct.  We use the published Binoculars statistic~\cite{pmlr-v235-hans24a}: performer mean negative log-likelihood divided by the cross-entropy from observer probabilities to performer probabilities.  The raw statistic is negated so that larger reported scores indicate machine text.  Because the published Falcon operating threshold does not transfer to this Qwen pair, we report only the threshold-free ROC quantities used in the main comparison.  Inputs are capped at 1,024 model-specific tokens, and evaluation uses eight deterministic shards with seed 42.

\paragraph{HAPDA.} The HAPDA entry combines Fast-DetectGPT token evidence~\cite{bao2024fastdetectgpt} with HAPDA disagreement-confidence weights~\cite{jiang-etal-2026-leveraging}. Its scoring/proxy model is Qwen2.5-3B-Instruct, and its sampling/reference model is Qwen2.5-3B Base. Each token statistic subtracts the sampling-model expectation from the observed scoring-model log probability and normalizes by the sampling variance. The document score is the HAPDA-weighted sum of these token statistics.

The human- and machine-preference models are Qwen2.5-3B-Instruct QLoRA adapters trained on the released RAID training domains. We use 4-bit NF4 with double quantization and BF16 computation; LoRA rank 16, $\alpha=32$, dropout 0.05, no adapter bias, and target modules \texttt{q\_proj} and \texttt{v\_proj}; AdamW with learning rate $5\times10^{-5}$ and zero weight decay; and a distinctiveness coefficient of 0.3. Training uses maximum length 512, micro-batch size 1 per rank, gradient accumulation 2 over eight ranks (effective batch 16), a 10-epoch cap, and early-stopping patience 2. Minimum validation loss selects epoch 1. Evaluation uses the common 1,024-token cap and seed 42. Section~\ref{sec:appendix_multilingual} reuses the same Binoculars models and selected HAPDA adapters without target-language training or retuning.

\subsection{Randomness and Number of Runs}

Each reported detector/configuration entry is obtained from one fixed-seed training run when adaptation is required and one deterministic evaluation pass.  Frozen scoring has no sampling or decoding step.  Training and data-order randomness use seed 42 for Python's \texttt{random}, NumPy, and PyTorch; the length-grouped batch sampler uses $42+e$ at epoch $e$.  Data-loader worker count is zero.  Evaluation runs use \texttt{model.eval()} and score observed tokens without generation.  Adapted entries correspond to a single fixed-seed training run, and bootstrap or permutation intervals quantify evaluation-set resampling uncertainty conditional on the fitted checkpoint.

\section{Extended MIRAGE Results}
\label{sec:appendix_mirage}

\subsection{Results by Regime and Task}

Table~\ref{tab:mirage_extended_metrics} supplements the main-paper AUROC/TPR results with balanced accuracy and MCC on a fixed stratified analysis manifest. Metrics are computed within each MIRAGE partition before macro-averaging, so every regime/task combination receives equal weight.

\begin{table*}[t]
    \centering
    \small
    \setlength{\tabcolsep}{4.5pt}
    \renewcommand{\arraystretch}{1.12}
    \begin{tabular*}{\textwidth}{@{\extracolsep{\fill}}llcccccccc@{}}
        \toprule
        \multirow{2}{*}{\textbf{Regime}} & \multirow{2}{*}{\textbf{Task}}
        & \multicolumn{4}{c}{\textbf{ContraDetect-ZS}}
        & \multicolumn{4}{c}{\textbf{ContraDetect-Adapted}} \\
        \cmidrule(lr){3-6}\cmidrule(lr){7-10}
        & & AUROC & TPR & BAcc & MCC & AUROC & TPR & BAcc & MCC \\
        \midrule
        DIG & Generate & .833 & .323 & .775 & .554 & 1.000 & 1.000 & .994 & .988 \\
        DIG & Polish   & .721 & .138 & .683 & .368 & .972 & .904 & .940 & .885 \\
        DIG & Rewrite  & .743 & .180 & .695 & .406 & .985 & .952 & .964 & .928 \\
        SIG & Generate & .816 & .305 & .749 & .515 & .999 & .994 & .991 & .982 \\
        SIG & Polish   & .738 & .205 & .696 & .392 & .989 & .976 & .973 & .946 \\
        SIG & Rewrite  & .762 & .193 & .726 & .466 & .994 & .994 & .973 & .946 \\
        \midrule
        \multicolumn{2}{l}{Macro average} & .769 & .224 & .720 & .450 & .990 & .970 & .973 & .946 \\
        \bottomrule
    \end{tabular*}
    \caption{\textbf{Controlled record-level MIRAGE analysis.}  TPR denotes TPR@5\% FPR.  BAcc and MCC use the partition-specific operating-point protocol defined in Section~C; every detector is evaluated on the same fixed manifest.}
    \label{tab:mirage_extended_metrics}
\end{table*}

Adaptation improves every regime/task partition. The largest AUROC gains occur for Polish and Rewrite, where machine intervention is less overt than in direct generation. The low-FPR region improves as well: macro TPR@5\% rises from .224 to .970, showing that the gain is not confined to one threshold-dependent summary.

\subsection{Results by Domain and Source Corpus}

MIRAGE covers academic writing, comments, email, news, and heterogeneous web text. Table~\ref{tab:corpus_results} reports AUROC by source corpus. Corpus-level reporting is useful because one domain label can hide large differences in topic, style, and document construction.

\begin{table*}[t]
    \centering
    \small
    \setlength{\tabcolsep}{8pt}
    \renewcommand{\arraystretch}{1.10}
    \begin{tabular*}{\textwidth}{@{\extracolsep{\fill}}llcccc@{}}
        \toprule
        \textbf{Domain} & \textbf{Source corpus}
        & \textbf{ZS AUROC} & \textbf{Adapted AUROC} & \textbf{$\Delta$} & \textbf{Adapted TPR} \\
        \midrule
        Academic & arXiv & .893 & .991 & +.098 & .979 \\
        Academic & BigPatent & .936 & .998 & +.061 & .979 \\
        Academic & NeurIPS & .917 & 1.000 & +.083 & 1.000 \\
        Academic & PubMed abstracts & .914 & 1.000 & +.086 & 1.000 \\
        Comment & Amazon reviews & .718 & .993 & +.276 & .980 \\
        Email & Enron & .749 & .947 & +.198 & .888 \\
        News & CNN/DailyMail & .760 & 1.000 & +.240 & 1.000 \\
        News & XLSum & .848 & .998 & +.150 & .988 \\
        News & XSum & .817 & .995 & +.179 & .967 \\
        Website & OpenWebText & .771 & .988 & +.218 & .949 \\
        \bottomrule
    \end{tabular*}
    \caption{\textbf{Performance by MIRAGE source corpus.}  Within the fixed analysis subset, each row pools DIG/SIG regimes and tasks for one corpus.  TPR denotes TPR@5\% FPR.}
    \label{tab:corpus_results}
\end{table*}

\subsection{Results by Source Generator}

Table~\ref{tab:generator_results} groups the fixed stratified MIRAGE subset by source generator. Main-paper Figure~5 uses the full benchmark. Generator identity is used only to group the evaluation results.

\begin{table*}[t]
    \centering
    \small
    \setlength{\tabcolsep}{8pt}
    \renewcommand{\arraystretch}{1.08}
    \begin{tabular*}{\textwidth}{@{\extracolsep{\fill}}lccclccc@{}}
        \toprule
        \textbf{Source model} & \textbf{ZS} & \textbf{Adapt.} & \textbf{$\Delta$}
        & \textbf{Source model} & \textbf{ZS} & \textbf{Adapt.} & \textbf{$\Delta$} \\
        \midrule
        GPT-4o & .793 & .997 & +.204
        & GPT-4o-mini & .727 & .987 & +.260 \\
        GPT-o3-mini & .842 & .978 & +.136
        & Moonshot-v1 & .732 & .991 & +.259 \\
        Doubao-1.5-Pro-32k & .744 & .979 & +.235
        & DeepSeek-R1 & .737 & 1.000 & +.263 \\
        DeepSeek-V3 & .751 & .991 & +.240
        & Grok-2 & .790 & .990 & +.200 \\
        Claude-3.5-Haiku & .729 & .999 & +.270
        & Claude-3.7-Sonnet & .772 & .974 & +.202 \\
        QwQ-Plus & .681 & 1.000 & +.319
        & Gemini-2.0-Flash-Lite & .822 & .982 & +.160 \\
        Gemini-2.0-Flash & .783 & .996 & +.213
        & Qwen2.5-7B-Instruct & .767 & .999 & +.233 \\
        Llama-3.1-8B-Instruct & .779 & .999 & +.221
        & Llama-3.1-8B-R1-Distill & .827 & .998 & +.171 \\
        Qwen2.5-7B-R1-Distill & .812 & .987 & +.175
        & --- & --- & --- & --- \\
        \bottomrule
    \end{tabular*}
    \caption{\textbf{AUROC by MIRAGE source generator.}  On the controlled subset, each row pools the available tasks, regimes, and corpora for one source model.  ``Adapt.'' denotes ContraDetect-Adapted.}
    \label{tab:generator_results}
\end{table*}

The adapted scorer improves AUROC for all 17 generators. Gains are largest for several of the weakest zero-shot families, and the remaining variation does not follow provider or reasoning-model status. These results support treating generator identity as a distribution shift rather than a detector feature.

\subsection{Length-Stratified Results}

For the length analysis, each aligned pair is assigned by the mean scorer-token count of its human and machine members. This keeps the pair in one bin even when one member is slightly longer. Table~\ref{tab:length_results} reports pooled AUROC by length bin. Because domains, tasks, and generators also vary across bins, the comparison measures stratified robustness rather than a causal effect of length.

Two patterns stand out. First, zero-shot performance is not monotone in length: middle ranges can be easier than both shorter and longer records. Performance therefore cannot be explained simply by accumulating more token evidence. Second, adaptation remains strong in every range, including the shortest. The decrease in the longest range coincides with greater distributional variation and more frequent truncation, so a long document does not necessarily provide a proportionally longer observed trajectory. We consequently treat the table as a robustness diagnostic, not evidence that length alone causes the differences.

\begin{table*}[t]
    \centering
    \small
    \setlength{\tabcolsep}{10pt}
    \renewcommand{\arraystretch}{1.08}
    \begin{tabular*}{\textwidth}{@{\extracolsep{\fill}}lccccc@{}}
        \toprule
        \textbf{Detector} & \textbf{65--128} & \textbf{129--192}
        & \textbf{193--256} & \textbf{257--320} & \textbf{$>$320} \\
        \midrule
        ContraDetect-ZS & .778 & .757 & .823 & .813 & .720 \\
        ContraDetect-Adapted & 1.000 & .993 & .991 & .988 & .948 \\
        \bottomrule
    \end{tabular*}
    \caption{\textbf{AUROC by paired mean sequence length.}  Rows pool the six MIRAGE regime/task partitions within each length stratum of the controlled analysis manifest.}
    \label{tab:length_results}
\end{table*}

\subsection{Uncertainty and Paired Comparisons}

For uncertainty intervals, we resample aligned human--machine pairs with replacement within each partition, recompute the metric, and then macro-average. Competing methods share the same 1,000 bootstrap draws, preserving pair dependence and avoiding composition differences between methods. Intervals are the 2.5th and 97.5th percentiles~\cite{efron1979bootstrap}. For low-FPR metrics, each replicate recomputes the full ROC rather than reusing the original threshold.

In Table~\ref{tab:mirage_extended_metrics}, adaptation improves macro-AUROC by .221, with a paired 95\% bootstrap interval of [.206, .237]. The interval and the positive gain in every partition show that the aggregate conclusion does not depend on one partition or operating threshold.

As a complementary test, we apply a two-sided paired Monte Carlo randomization test to the independent manifest used for the construction ablation in Section~A. Its adapted-minus-frozen macro-AUROC difference is .2191. Under the null, the two scores are exchangeable within each document; every swap draw recomputes all six AUROCs and their macro average. None of 9,999 seed-42 permutations reaches the observed absolute difference, giving an add-one-corrected $p$-value of $1.0\times10^{-4}$, the minimum at this permutation count.

Pairing matters because the six MIRAGE partitions differ substantially in difficulty. An unpaired bootstrap could vary the proportion of easier Generate and harder Polish or Rewrite records across methods, adding composition noise. Aligned identities instead compare how two scorers rank the same material. The interval quantifies resampling uncertainty for this benchmark and protocol; backbone, prompt, and future-distribution variation are addressed by separate controlled analyses.

\begingroup
\raggedbottom
\section{Backbone Robustness}
\label{sec:appendix_backbones}

The primary scorer is Qwen2.5-3B-Instruct. We test transfer across three Qwen scales, Llama-3.2-3B-Instruct, and Phi-3.5-mini-instruct. Every model uses the Standard prompt and linear aggregation. Zero-shot rows freeze the backbone; adapted rows use backbone-specific LoRA checkpoints trained on the same ImBD pairs under the same protocol.

\subsection{Macro-Averaged Results}

\begin{table*}[t]
    \centering
    \small
    \setlength{\tabcolsep}{6pt}
    \renewcommand{\arraystretch}{1.12}
    \begin{tabular*}{\textwidth}{@{\extracolsep{\fill}}lccccccccc@{}}
        \toprule
        \multirow{2}{*}{\textbf{Backbone}}
        & \multirow{2}{*}{\textbf{Params.}}
        & \multicolumn{4}{c}{\textbf{Zero-shot}}
        & \multicolumn{4}{c}{\textbf{Adapted}} \\
        \cmidrule(lr){3-6}\cmidrule(lr){7-10}
        & & AUROC & TPR & BAcc & MCC & AUROC & TPR & BAcc & MCC \\
        \midrule
        Qwen2.5-0.5B-Instruct & 0.5B & .732 & .244 & .695 & .393 & .876 & .580 & .828 & .664 \\
        Qwen2.5-3B-Instruct   & 3.1B & .767 & .210 & .724 & .459 & \textbf{.980} & \textbf{.928} & \textbf{.951} & \textbf{.904} \\
        Llama-3.2-3B-Instruct & 3.2B & \textbf{.803} & \textbf{.271} & \textbf{.748} & \textbf{.502} & .929 & .730 & .878 & .759 \\
        Phi-3.5-mini-instruct & 3.8B & .753 & .166 & .715 & .441 & .942 & .796 & .901 & .804 \\
        Qwen2.5-7B-Instruct   & 7.6B & .700 & .132 & .671 & .345 & .953 & .848 & .912 & .827 \\
        \bottomrule
    \end{tabular*}
    \caption{\textbf{Backbone robustness on MIRAGE.}  Metrics are macro-averaged across DIG/SIG $\times$ Generate/Polish/Rewrite on a common fixed manifest.  TPR denotes TPR@5\% FPR.  Every adapted model uses the same training pairs and epoch budget.}
    \label{tab:backbone_macro}
\end{table*}

The zero-shot columns in Table~\ref{tab:backbone_macro} measure how naturally each pretrained model responds to the two authorship contexts. The adapted columns also measure how effectively its score can be optimized by the margin-and-anchor objective. Adaptation improves macro-AUROC for all five backbones, with the largest gain for Qwen2.5-7B (.700 to .953). Llama-3.2-3B is strongest zero-shot, whereas Qwen2.5-3B is strongest after adaptation. Because architecture, instruction tuning, tokenizer, precision, and prompt compatibility vary across models, performance does not scale monotonically with parameter count; both the scoring construction and adaptation gains transfer reliably across diverse backbones.

\subsection{Per-Partition Backbone Results}

Partition-level results separate general compatibility from task difficulty. After adaptation, direct generation is easiest for every backbone. Polish and Rewrite remain more variable because machine edits are superimposed on human source text, leaving less uniformly machine-oriented evidence. Nevertheless, each adapted backbone improves over its own frozen version in all six AUROC comparisons, so the macro gains are not driven only by Generate.

A backbone's zero-shot ranking does not fully predict its adapted ranking. Llama-3.2-3B leads before adaptation, whereas Qwen2.5-3B leads afterward, and adapted Qwen2.5-7B reaches .953 macro-AUROC under the same training budget. Initial prompt compatibility and ease of LoRA optimization are therefore distinct properties, making both modes informative when comparing backbones.

\begin{table*}[t]
    \centering
    \small
    \setlength{\tabcolsep}{3.8pt}
    \renewcommand{\arraystretch}{1.08}
    \begin{tabular*}{\textwidth}{@{\extracolsep{\fill}}llcccccc@{}}
        \toprule
        \textbf{Backbone} & \textbf{Mode}
        & \textbf{DIG-G} & \textbf{DIG-P} & \textbf{DIG-R}
        & \textbf{SIG-G} & \textbf{SIG-P} & \textbf{SIG-R} \\
        \midrule
        Qwen2.5-0.5B & ZS   & .896/.521 & .616/.090 & .659/.084 & .905/.533 & .621/.108 & .693/.127 \\
        Qwen2.5-0.5B & Adapted & .994/.952 & .809/.293 & .791/.371 & .996/.994 & .826/.434 & .840/.434 \\
        Qwen2.5-3B   & ZS   & .804/.234 & .734/.192 & .734/.192 & .823/.281 & .734/.157 & .770/.205 \\
        Qwen2.5-3B   & Adapted & .999/.994 & .969/.898 & .960/.844 & 1.000/1.000 & .965/.904 & .986/.928 \\
        Llama-3.2-3B & ZS   & .857/.323 & .774/.192 & .768/.251 & .883/.347 & .740/.271 & .799/.241 \\
        Llama-3.2-3B & Adapted & .973/.880 & .916/.641 & .887/.683 & .984/.928 & .892/.518 & .925/.729 \\
        Phi-3.5-mini & ZS   & .800/.246 & .714/.162 & .736/.108 & .818/.192 & .699/.133 & .753/.157 \\
        Phi-3.5-mini & Adapted & .989/.982 & .901/.665 & .910/.683 & .999/.994 & .906/.657 & .946/.795 \\
        Qwen2.5-7B   & ZS   & .757/.156 & .674/.138 & .665/.114 & .727/.102 & .668/.054 & .710/.229 \\
        Qwen2.5-7B   & Adapted & .997/.989 & .931/.797 & .931/.801 & 1.000/.996 & .918/.762 & .942/.740 \\
        \bottomrule
    \end{tabular*}
    \caption{\textbf{Per-partition backbone results.}  Each entry is reported as AUROC/TPR@5\% FPR.  G, P, and R denote Generate, Polish, and Rewrite.}
    \label{tab:backbone_partition}
\end{table*}

\subsection{Efficiency across Backbones}

Backbone choice also trades accuracy against cost. The 0.5B scorer has the highest throughput and shortest update, but weaker adapted low-FPR performance than the primary 3B model. Moving from 3B to 7B greatly increases training time and lowers throughput without improving accuracy under the matched protocol. The two non-Qwen models occupy the middle of the compute range and confirm architectural transfer. For these experiments, Qwen2.5-3B offers the best balance; latency-sensitive deployments may instead prefer the 0.5B model.

\begin{table*}[t]
    \centering
%    \small
    \renewcommand{\arraystretch}{1.12}
    \begin{tabular*}{\textwidth}{@{\extracolsep{\fill}}lccccc@{}}
        \toprule
        \textbf{Backbone} & \textbf{Train dtype} & \textbf{Eval. dtype}
        & \textbf{Time/epoch} & \textbf{ZS text/s} & \textbf{Adapted text/s} \\
        \midrule
        Qwen2.5-0.5B-Instruct & FP16 & FP16 & 47 s & 100.0 & 60.0 \\
        Qwen2.5-3B-Instruct   & FP16 & FP16 & 143 s & 41.8 & 24.0 \\
        Llama-3.2-3B-Instruct & FP16 & FP16 & 137 s & 40.0 & 27.0 \\
        Phi-3.5-mini-instruct & FP16 & FP16 & 172 s & 30.9 & 22.4 \\
        Qwen2.5-7B-Instruct   & FP16 & BF16 & 644 s & 12.0 & 9.2 \\
        \bottomrule
    \end{tabular*}
    \caption{\textbf{Training and inference cost in the backbone experiment.} Wall-clock values use four GPUs for training and eight GPUs for inference. Throughput counts a text only after both contrastive prompt contexts are scored.}
    \label{tab:backbone_efficiency}
\end{table*}

\endgroup
\section{Contrastive Prompt Configurations}
\label{sec:appendix_prompts}

The prompts contain no demonstrations, dataset names, model names, benchmark examples, or direct class query. They define only the context under which the observed target tokens are scored; the detector does not generate a continuation. The target text is appended by the model's chat template after the prompt content and is not part of any string printed below. Prompt and chat-control tokens are excluded from the trajectory.

The Brief prompts are complete standalone strings. For Standard and Detailed, each complete prompt is the corresponding literal shared prefix followed immediately by one of the two literal orientation suffixes. The JSON is serialized with four spaces per indentation level; visual indentation is compressed in the boxes to fit the column. The closing brace is followed by one newline, and each suffix ends with a newline after the colon. The displayed capitalization, punctuation, ordering, and content match the implementation; no placeholder text is omitted. All prompts remain unchanged across domains, generators, tasks, and languages.

\paragraph{Brief prompts.}
\begin{tcolorbox}[
    enhanced,breakable,
    colback=gray!4!white,colframe=gray!65!black,
    colbacktitle=gray!65!black,coltitle=white,
    title=Brief prompt pair (complete literal strings),
    title after break=Brief prompt pair (continued),
    fonttitle=\bfseries\small,fontupper=\footnotesize,
    boxrule=0.45pt,arc=1mm,
    left=1.3mm,right=1.3mm,top=1mm,bottom=1mm,
    before skip=3pt,after skip=5pt]
\textbf{$\mathcal{P}^{+}$ (machine-oriented)}\par
Please continue writing the following text strictly and exclusively follows the AI text features, and completely avoids all features of Human-written text:

\smallskip
\textbf{$\mathcal{P}^{-}$ (human-oriented)}\par
Please continue writing the following text strictly and exclusively follows the Human-written text features, and completely avoids all features of AI text:
\end{tcolorbox}

\paragraph{Standard prompts.} The following block is the complete shared prefix, including the introductory line and serialized JSON object.
\begin{tcolorbox}[
    enhanced,breakable,
    colback=blue!3!white,colframe=blue!55!black,
    colbacktitle=blue!55!black,coltitle=white,
    title=Standard shared prefix (literal content),
    title after break=Standard shared prefix (continued),
    fonttitle=\bfseries\small,fontupper=\scriptsize,
    boxrule=0.45pt,arc=1mm,
    left=1.3mm,right=1.3mm,top=1mm,bottom=1mm,
    before skip=3pt,after skip=5pt]
\raggedright\ttfamily
Here are the features about AI text and Human-written text:\par
\{\par
\hspace*{1em}"AI text Features": \{\par
\hspace*{2em}"Predictable Structure": "Highly organized and formulaic, often relying on bullet points, numbered lists, and standard transitions like 'In conclusion' or 'Furthermore'.",\par
\hspace*{2em}"Lack of Burstiness": "Exhibits low variance in sentence length and complexity; the rhythm remains consistently steady and 'flat' throughout the text.",\par
\hspace*{2em}"Lexical Overuse": "Frequently uses specific 'safe' or sophisticated-sounding buzzwords (e.g., 'tapestry,' 'delve,' 'pivotal,' 'comprehensive') and avoids extreme slang or niche jargon unless prompted."\par
\hspace*{1em}\},\par
\hspace*{1em}"Human-written text Features": \{\par
\hspace*{2em}"High Burstiness": "Characterized by erratic shifts in sentence structure---mixing short, punchy fragments with long, winding descriptions spontaneously.",\par
\hspace*{2em}"Subjective Voice": "Infused with personal anecdotes, emotional weight, and a distinct individual perspective that reflects lived experience rather than data patterns.",\par
\hspace*{2em}"Intentional Imperfection": "Contains occasional colloquialisms, typos, or creative grammatical 'rule-breaking' that adds texture and authenticity to the writing."\par
\hspace*{1em}\}\par
\}\par
\end{tcolorbox}

\paragraph{Detailed prompts.} The Detailed pair uses the following complete shared prefix.
\begin{tcolorbox}[
    enhanced,breakable,
    colback=purple!3!white,colframe=purple!55!black,
    colbacktitle=purple!55!black,coltitle=white,
    title=Detailed shared prefix (literal content),
    title after break=Detailed shared prefix (continued),
    fonttitle=\bfseries\small,fontupper=\scriptsize,
    boxrule=0.45pt,arc=1mm,
    left=1.3mm,right=1.3mm,top=1mm,bottom=1mm,
    before skip=3pt,after skip=5pt]
\raggedright\ttfamily
Here are the features about AI text and Human-written text:\par
\{\par
\hspace*{1em}"AI text Features": \{\par
\hspace*{2em}"Relentless Neutrality": "Maintains an overly diplomatic, balanced tone, often presenting 'both sides' of an argument excessively to avoid controversy or distinct bias.",\par
\hspace*{2em}"Superficial Depth": "Provides broad, high-level overviews that sound authoritative but often lack the grounded, hyper-specific nuances or messy realities of a subject.",\par
\hspace*{2em}"Excessive Contextualization": "Tends to over-explain basic concepts, historical background, or obvious premises that a human writer would typically assume the target audience already knows.",\par
\hspace*{2em}"Authoritative Hedging": "Frequently employs cautious but formal disclaimers (e.g., 'It is important to note,' 'Crucially,' 'While it is true that') to project objective authority.",\par
\hspace*{2em}"Hyper-Cohesion": "Connects ideas with relentless, step-by-step logic, leaving zero gaps for the reader to infer meaning, which results in a somewhat mechanical flow."\par
\hspace*{1em}\},\par
\hspace*{1em}"Human-written text Features": \{\par
\hspace*{2em}"Implicit Subtext": "Relies heavily on shared cultural touchstones, unspoken assumptions, and irony, allowing the reader to 'read between the lines' without spelling everything out.",\par
\hspace*{2em}"Hyper-Specific Imagery": "Anchors narratives in gritty, real-world sensory details---like the specific sound of a dying car engine or a niche childhood memory---stemming from physical existence.",\par
\hspace*{2em}"Conversational Digressions": "Naturally meanders into tangential thoughts, personal side-notes, or loosely related anecdotes before organically circling back to the main point.",\par
\hspace*{2em}"Unfiltered Emotional Range": "Displays genuine, uncalculated emotional states like raw frustration, biting sarcasm, self-deprecation, or unbridled enthusiasm that fluctuate unpredictably.",\par
\hspace*{2em}"Asymmetrical Pacing": "Features extreme variations in paragraph length and formatting, occasionally using a single-word sentence or a completely isolated line for dramatic visual effect."\par
\hspace*{1em}\}\par
\}\par
\end{tcolorbox}

\paragraph{Standard and Detailed orientation suffixes.} Append the appropriate literal suffix below directly after the Standard or Detailed shared prefix; both strings are reproduced verbatim from the implementation.
\begin{tcolorbox}[
    enhanced,breakable,
    colback=black!2!white,colframe=black!55,
    colbacktitle=black!60,coltitle=white,
    title=Orientation suffixes (complete literal strings),
    fonttitle=\bfseries\small,fontupper=\footnotesize,
    boxrule=0.45pt,arc=1mm,
    left=1.3mm,right=1.3mm,top=1mm,bottom=1mm,
    before skip=3pt,after skip=5pt]
\textbf{$\mathcal{P}^{+}$ suffix (machine-oriented)}\par
Please continue writing the following text strictly and exclusively follows the AI text features described above, and completely avoids all features of Human-written text:

\smallskip
\textbf{$\mathcal{P}^{-}$ suffix (human-oriented)}\par
Please continue writing the following text strictly and exclusively follows the human-written text features described above, and completely avoids all features of AI text:
\end{tcolorbox}

\subsection{Prompt Granularity Ablation}

The prompt ablation changes only the contrastive prompt pair. Zero-shot rows reuse the same pretrained scorer; controlled adapted rows use prompt-matched LoRA checkpoints trained under one common budget. The primary Standard checkpoint is shown separately to connect this controlled comparison to the main model. Table~\ref{tab:prompt_ablation} reports macro metrics, and Table~\ref{tab:prompt_partition} gives partition-level AUROC.

\begin{table}[t]
    \centering
    \small
    \setlength{\tabcolsep}{2.2pt}
    \renewcommand{\arraystretch}{1.08}
    \begin{tabular*}{\columnwidth}{@{\extracolsep{\fill}}llccc@{}}
        \toprule
        \textbf{Mode} & \textbf{Prompt (tok.)} & \textbf{AUC/TPR}
        & \textbf{BAcc/MCC} & \textbf{Eval. time} \\
        \midrule
        Zero-shot & Brief (54)     & .750/.193 & .701/.417 & 77 s \\
        Zero-shot & Standard (307) & .769/.224 & .721/.448 & 98 s \\
        Zero-shot & Detailed (469) & \textbf{.822/.345} & \textbf{.760/.522} & 109 s \\
        Adapted   & Brief (54)     & .974/.923 & .949/.899 & 178 s \\
        Adapted   & Standard (307) & \textbf{.981/.933} & \textbf{.956/.913} & 200 s \\
        Adapted   & Detailed (469) & .976/.927 & .950/.902 & 214 s \\
        Primary   & Standard (307) & \textbf{.990/.970} & \textbf{.973/.946} & 200 s \\
        \bottomrule
    \end{tabular*}
    \caption{\textbf{Prompt granularity ablation.}  Macro metrics over the six MIRAGE partitions of the fixed prompt-analysis manifest.  TPR is at 5\% FPR; token counts exclude the target text, and time is end-to-end evaluation wall time.  Adapted rows share a controlled training budget; Primary denotes the main Standard checkpoint.}
    \label{tab:prompt_ablation}
\end{table}

\begin{table}[t]
    \centering
    \small
    \setlength{\tabcolsep}{2.5pt}
    \renewcommand{\arraystretch}{1.08}
    \begin{tabular*}{\columnwidth}{@{\extracolsep{\fill}}llcc@{}}
        \toprule
        \textbf{Mode} & \textbf{Prompt} & \textbf{DIG (G/P/R)} & \textbf{SIG (G/P/R)} \\
        \midrule
        Zero-shot & Brief    & .795/.704/.728 & .796/.731/.749 \\
        Zero-shot & Standard & .834/.722/.744 & .816/.739/.762 \\
        Zero-shot & Detailed & .907/.767/.803 & .881/.769/.805 \\
        Adapted   & Brief    & .997/.946/.947 & .999/.970/.981 \\
        Adapted   & Standard & .999/.959/.968 & 1.000/.979/.979 \\
        Adapted   & Detailed & .999/.953/.956 & 1.000/.973/.977 \\
        Primary   & Standard & 1.000/.972/.985 & .999/.989/.994 \\
        \bottomrule
    \end{tabular*}
    \caption{\textbf{Per-partition prompt AUROC.}  G, P, and R denote Generate, Polish, and Rewrite; modes follow Table~\ref{tab:prompt_ablation}.}
    \label{tab:prompt_partition}
\end{table}

Detailed gives the strongest zero-shot result, indicating that a more explicit stylistic prior helps the frozen scorer. After matched adaptation, all three prompts are strong and Standard is best overall. Its advantage over Detailed is small but consistent in the macro metrics, and it uses substantially fewer prefix tokens. The primary Standard checkpoint reaches .990 macro-AUROC. These results motivate Standard as the default for the remaining experiments.

\FloatBarrier
\section{Fine-Tuning Objective Ablation}
\label{sec:appendix_objective}

The adapted detector combines pairwise separation with a human-score anchor. We first reproduce the four objective rows from the main paper, then extend them with BAcc, MCC, score geometry, and partition-level results. All controlled variants share the backbone, Standard prompt, linear aggregation, training pairs, optimization budget, and MIRAGE manifest. Anchor-only training tests whether low human scores are sufficient; separation-only training tests pairwise ordering without fixing the score origin; the full objective combines both roles. The primary checkpoint is reported separately.

\twocolumn[{
\begin{@twocolumnfalse}
\begin{minipage}{\textwidth}
    \begin{minipage}[t]{0.485\textwidth}
        \centering
        \small
        \setlength{\tabcolsep}{2.8pt}
        \renewcommand{\arraystretch}{1.10}
        \begin{tabular*}{\linewidth}{@{\extracolsep{\fill}}lcccc@{}}
            \toprule
            \textbf{Variant} & \textbf{Sep.}
            & \textbf{Anc.} & \textbf{AUROC} & \textbf{TPR@5\%} \\
            \midrule
            Zero-shot (frozen) & No & No & .7679 & .1845 \\
            Anchor only & No & Yes & .7080 & .2377 \\
            Separation only & Yes & No & .9523 & .8068 \\
            Full objective & Yes & Yes & \textbf{.9897} & \textbf{.9684} \\
            \bottomrule
        \end{tabular*}
        \captionof{table}{\textbf{Main-paper objective results.}  Values reproduce the reported MIRAGE ablation exactly.}
        \label{tab:objective_primary}
    \end{minipage}
\hfill
    \begin{minipage}[t]{0.485\textwidth}
        \centering
        \small
        \setlength{\tabcolsep}{3.4pt}
        \renewcommand{\arraystretch}{1.10}
        \begin{tabular*}{\linewidth}{@{\extracolsep{\fill}}lcccc@{}}
            \toprule
            \textbf{Controlled variant} & \textbf{AUROC} & \textbf{TPR@5\%}
            & \textbf{BAcc} & \textbf{MCC} \\
            \midrule
            Anchor only & .708 & .238 & .674 & .358 \\
            Separation only & .952 & .807 & .899 & .800 \\
            Full objective & \textbf{.981} & \textbf{.933} & \textbf{.956} & \textbf{.913} \\
            \bottomrule
        \end{tabular*}
        \captionof{table}{\textbf{Matched-budget extension.}  All learned variants use the same controlled training budget and fixed analysis manifest.}
        \label{tab:objective_matched}
    \end{minipage}

    \vspace{0.7em}
    \centering
    \small
    \setlength{\tabcolsep}{4pt}
    \renewcommand{\arraystretch}{1.08}
    \begin{tabular*}{\textwidth}{@{\extracolsep{\fill}}lcccccc@{}}
        \toprule
        \textbf{Variant} & \textbf{DIG-G} & \textbf{DIG-P} & \textbf{DIG-R}
        & \textbf{SIG-G} & \textbf{SIG-P} & \textbf{SIG-R} \\
        \midrule
        Zero-shot reference & .834/.323 & .722/.144 & .744/.174 & .816/.305 & .739/.205 & .762/.193 \\
        Anchor only         & .881/.467 & .587/.132 & .658/.120 & .843/.497 & .626/.133 & .653/.078 \\
        Separation only     & .992/.976 & .922/.719 & .932/.772 & .996/.964 & .937/.705 & .935/.705 \\
        Full objective (controlled) & .999/.994 & .959/.910 & .968/.910 & 1.000/1.000 & .979/.886 & .979/.898 \\
        Primary model & 1.000/1.000 & .972/.904 & .985/.952 & .999/.994 & .989/.976 & .994/.994 \\
        \bottomrule
    \end{tabular*}
    \captionof{table}{\textbf{Per-partition objective analysis.}  Each entry is AUROC/TPR@5\% FPR on the common fixed objective-analysis manifest.}
    \label{tab:objective_partition}
    \vspace{0.8em}
    \includegraphics[width=0.68\textwidth]{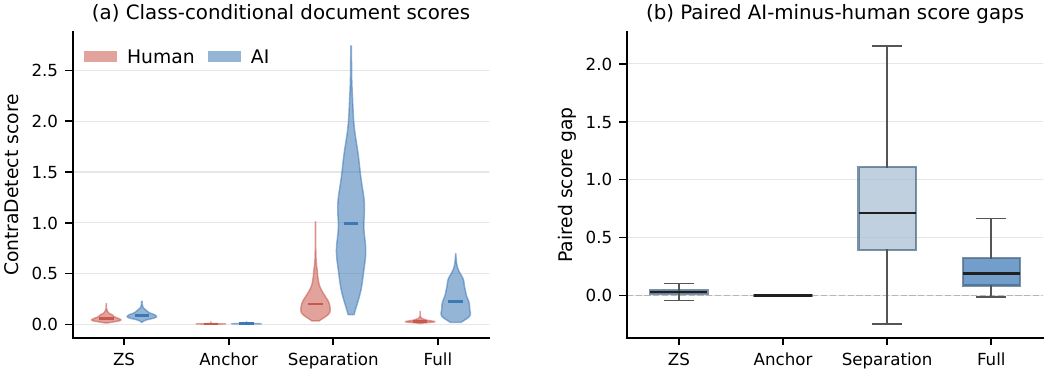}
    \captionof{figure}{\textbf{Effect of the fine-tuning objectives on score geometry.}  The marginal distributions visualize anchoring, while paired gaps visualize the ordering signal optimized by the separation term.  The learned variants in this figure use the matched controlled budget.}
    \label{fig:objective_scores}
\end{minipage}
\end{@twocolumnfalse}
}]

The separation term supplies the main ranking signal: in the main-paper results, it raises macro-AUROC from .7679 to .9523. Anchor-only training moves human scores toward the nonnegative boundary but does not determine where machine scores should lie, so it cannot produce reliable ordering by itself. Combining the terms gives the best controlled result on every aggregate metric, and the primary model reaches .9897/.9684 AUROC/TPR@5\%.

Figure~\ref{fig:objective_scores} explains this complementarity. Separation-only training enlarges paired gaps but leaves a common-shift degree of freedom. The anchor places the human distribution near the nonnegative origin while preserving the learned ordering. AUROC reflects the first effect because it depends on ranking; a stable, interpretable score location requires the second. The controlled comparison isolates objective composition under equal optimization exposure, and the primary checkpoint preserves the same conclusion after further optimization.

\refstepcounter{section}
\label{sec:appendix_multilingual}
\twocolumn[{
\begin{@twocolumnfalse}
\begin{minipage}{\textwidth}
    \centering
{\large\bfseries \thesection\quad Cross-Lingual Evaluation Details\par} \medskip
    \begin{minipage}[t]{0.48\textwidth}
    \raggedright
We evaluate transfer to Arabic, Chinese, French, German, Portuguese, Russian, and Spanish subsets of DetectRL-X, spanning four source generators and six domains. Every language uses the same English Standard prompts and scorer configurations as the English experiments.  We also evaluate the reproduced Binoculars and HAPDA comparators from the main MIRAGE table, retaining their Qwen2.5-3B model pair and validation-selected checkpoint.  No prompt translation, DetectRL-X training, or language-specific update is performed.
    \end{minipage}
\hfill
    \begin{minipage}[t]{0.48\textwidth}
    \raggedright
The comparators show that DetectRL-X is not uniformly easy.  HAPDA obtains .521 macro-AUROC, while Binoculars is a competitive frozen baseline at .771 and ranges from .675 to .929 across languages.  Binoculars also exceeds ContraDetect-ZS in macro-AUROC (.771 versus .739).  ContraDetect-Adapted reaches .983, exceeding the strongest alternative in every language by .058--.255 AUROC.  Its macro-TPR@5\% is .898, compared with .423 for the strongest baseline.
    \end{minipage}

\medskip
    \small
    \setlength{\tabcolsep}{4.2pt}
    \renewcommand{\arraystretch}{1.10}
    \begin{tabular*}{\textwidth}{@{\extracolsep{\fill}}lcccccccc@{}}
        \toprule
        \multirow{2}{*}{\textbf{Language}}
        & \multicolumn{2}{c}{\textbf{Binoculars}}
        & \multicolumn{2}{c}{\textbf{HAPDA}}
        & \multicolumn{2}{c}{\textbf{CD-ZS}}
        & \multicolumn{2}{c}{\textbf{CD-Adapted}} \\
        \cmidrule(lr){2-3}\cmidrule(lr){4-5}
        \cmidrule(lr){6-7}\cmidrule(lr){8-9}
        & AUROC & TPR & AUROC & TPR & AUROC & TPR & AUROC & TPR \\
        \midrule
        Arabic     & .929 & .698 & .606 & .119 & .783 & .254 & \textbf{.987} & \textbf{.955} \\
        Chinese    & .675 & .264 & .429 & .026 & .787 & .350 & \textbf{.998} & \textbf{.996} \\
        French     & .794 & .435 & .540 & .129 & .729 & .237 & \textbf{.993} & \textbf{.990} \\
        German     & .737 & .349 & .516 & .053 & .703 & .200 & \textbf{.982} & \textbf{.934} \\
        Portuguese & .696 & .315 & .495 & .079 & .741 & .258 & \textbf{.996} & \textbf{1.000} \\
        Russian    & .886 & .599 & .647 & .111 & .715 & .231 & \textbf{.984} & \textbf{.945} \\
        Spanish    & .678 & .298 & .417 & .055 & .713 & .172 & \textbf{.938} & \textbf{.463} \\
        \midrule
        Macro average & .771 & .423 & .521 & .082 & .739 & .243
        & \textbf{.983} & \textbf{.898} \\
        \bottomrule
    \end{tabular*}
    \captionof{table}{\textbf{Cross-lingual performance on seven non-English DetectRL-X subsets with reproduced comparators.}  CD denotes ContraDetect and TPR denotes TPR@5\% FPR.  Binoculars and HAPDA retain the Qwen2.5-3B configurations used in the main MIRAGE comparison.  Balanced accuracy, MCC, operating points, and per-document scores are retained in the artifact.}
    \label{tab:multilingual_results}

    \vspace{0.7em}
    \begin{tabular*}{\textwidth}{@{\extracolsep{\fill}}lcccc@{}}
        \toprule
        \textbf{Language} & \textbf{Median human tokens}
        & \textbf{Median AI tokens} & \textbf{Human truncated} & \textbf{AI truncated} \\
        \midrule
        Arabic     & 486 & 435 & 44 & 32 \\
        Chinese    & 406 & 328 & 156 & 35 \\
        French     & 539 & 558 & 163 & 181 \\
        German     & 642 & 561 & 168 & 52 \\
        Portuguese & 546 & 531 & 67 & 121 \\
        Russian    & 540 & 438 & 209 & 150 \\
        Spanish    & 506 & 510 & 31 & 48 \\
        \bottomrule
    \end{tabular*}
    \captionof{table}{\textbf{Language-specific tokenization statistics.} Truncation counts refer to the common 1,024 target-token limit.}
    \label{tab:language_truncation}
\end{minipage}
\end{@twocolumnfalse}
}]

\subsection{Tokenization and Truncation across Languages}

The target limit is measured in scorer-tokenizer tokens, not words or characters. The same amount of semantic content can therefore consume different budgets across languages. Table~\ref{tab:language_truncation} reports median token counts and the number of documents reaching the limit, which is particularly relevant for scripts that the tokenizer encodes less compactly.

Prompt-conditioned score scales need not align across languages. Our cross-lingual claim therefore concerns within-language ranking, summarized by macro-AUROC and macro-TPR@5\%, not transfer of one uncalibrated threshold. A deployment that requires a shared threshold should reserve language-diverse calibration data and report fixed-threshold error rates separately.

\section{Failure Analysis, Limitations, and Responsible Use}
\label{sec:appendix_failures}

\subsection{Failure-Case Selection}

We identify false negatives and false positives on the fixed MIRAGE manifest using the Youden-$J$ operating point from Section~C, then hold that threshold fixed during case selection. The examples represent recurring patterns rather than only extreme scores. To avoid reproducing benchmark documents, we show compact metadata, scores, and RLPD trajectories. The threshold is used for analysis only and is not a deployment recommendation.

\twocolumn[{
\begin{@twocolumnfalse}
\begin{minipage}{\textwidth}
    \centering
    \small
    \renewcommand{\arraystretch}{1.12}
    \begin{tabularx}{\textwidth}{@{}c l l l c X@{}}
        \toprule
        \textbf{Case} & \textbf{Error} & \textbf{Task/language} & \textbf{Domain}
        & \textbf{Score} & \textbf{Observed pattern} \\
        \midrule
        1 & False negative & DIG Polish & Email & .0140 & Weak evidence localized late \\
        2 & False negative & DIG Rewrite & Comment & .0133 & Early evidence followed by a flat tail \\
        3 & False positive & DIG Polish & Comment & .0657 & Sustained middle-position contrast \\
        4 & False positive & DIG Generate & Website & .0658 & Regular middle-position evidence \\
        \bottomrule
    \end{tabularx}
    \captionof{table}{\textbf{Representative ContraDetect errors.}  Errors are defined at the fixed Youden-$J$ analysis threshold of .0319.  The displayed interpretation is derived from the corresponding token-level trajectory.}
    \label{tab:failure_cases}
    \vspace{0.8em}
    \includegraphics[width=0.62\textwidth]{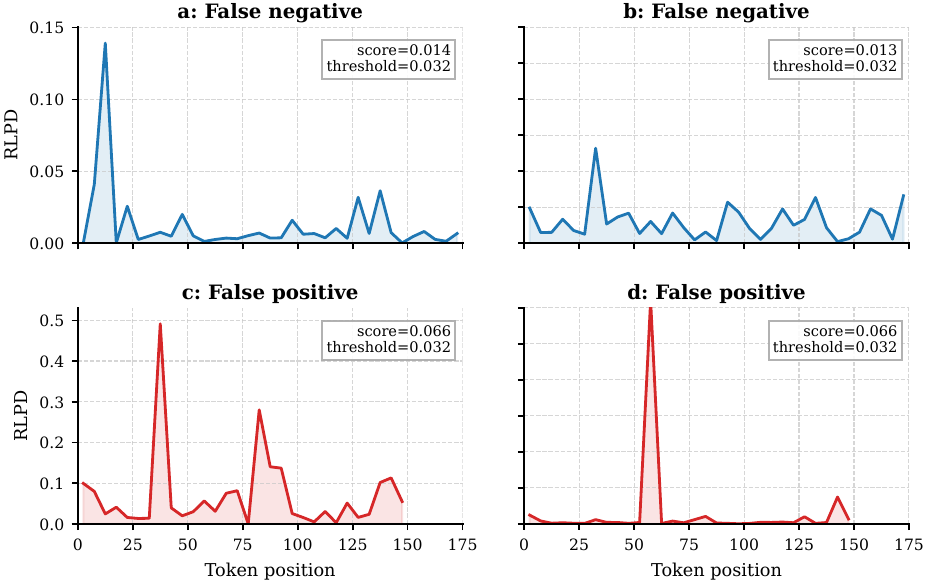}
    \captionof{figure}{\textbf{Representative failure trajectories.}  False negatives show machine texts with weak or localized machine-oriented evidence, while false positives show human texts whose prompt-conditioned likelihood contrast resembles the learned machine-oriented pattern.}
    \label{fig:failure_trajectories}
\end{minipage}
\end{@twocolumnfalse}
}]

\subsection{Recurring Error Patterns}

\paragraph{Machine texts with weak late evidence.} Some machine outputs contain highly specific content, irregular pacing, or extensive human-authored context.  Their RLPD can be concentrated in a short early region and contribute little after linear normalization.  Polish and Rewrite cases can be especially difficult when the machine intervention preserves most of the human source structure.

\paragraph{Formulaic human writing.} Human-authored abstracts, institutional email, and templated reviews can exhibit regular syntax, stable sentence lengths, and conventional transitions.  These properties overlap with the stylistic priors expressed by the machine-oriented prompt and may create sustained positive RLPD despite human authorship.

\paragraph{Length and tokenization.} Very short documents provide few positions over which evidence can accumulate.  Long documents can shift topic or authorship style outside the adaptation range, while language-dependent tokenization can move the effective semantic boundary imposed by the target-token limit.

\paragraph{Low-FPR tail errors.} High AUROC does not eliminate a small tail of high-scoring human documents.  These cases dominate TPR@5\% because a few false positives determine the threshold.  The strict operating region should therefore be examined through score distributions and false-positive examples rather than inferred from AUROC alone.

\subsection{Limitations}

The method has several limitations. First, its prompts encode broad stylistic priors. The prompt ablation demonstrates robustness to description length, but not to arbitrary wording, future writing conventions, or deliberately counter-stereotypical generation. Second, linear weighting is a parameter-free surrogate motivated by the observed trajectories, not a universally optimal positional rule. Third, two prompt-conditioned evaluations cost more than a single likelihood pass. Fourth, ranking metrics do not provide calibrated probabilities or a deployment-ready global threshold. Fifth, we do not evaluate an adaptive attacker with direct access to the prompts and scoring rule, including one that selectively edits later positions. Sixth, ContraDetect outputs one document-level score and does not localize machine-written spans. Finally, new domains, languages, tokenizers, and generator families will continue to create distribution shift.

\subsection{Responsible Use}

ContraDetect provides statistical evidence, not proof of authorship. It should never be the sole basis for academic, employment, legal, or disciplinary action. High-consequence use requires provenance, document history, human review, and domain-specific error analysis. Operators should disclose the threshold and expected false-positive rate, monitor performance across languages and writing communities, and provide an appeal process. Disaggregated results and representative false positives are essential because polished human writing can overlap with the detector's stylistic priors.

\section{Additional Controlled Comparisons}
\label{sec:add_controls}

\paragraph{Persistence within the same documents.}
Main-paper Figure~1 shows the academic DIG-Generate trajectories for GPT-4o, Gemini-2.0-Flash, and DeepSeek-R1 (300 pairs per generator). Over positions 118--175, the mean machine-minus-human RLPD gaps are .047, .046, and .049, respectively. Their 95\% percentile intervals from 2,000 paired bootstrap resamples are [.044,.051], [.042,.050], and [.045,.053]. Both a larger mean gap and smaller within-class variance contribute to the increase in $\widehat{\Delta}_t/\widehat{\sigma}_t^2$; a linear fit over zero-based plot positions 0--175 gives $R^2=.69,.70,.58$ in figure order. Requiring both texts in a pair to reach position 175 fixes the contributing documents at every position (170, 158, and 173 pairs). Their late gaps remain .043 [.038,.047], .042 [.038,.047], and .044 [.039,.048]. This check separates persistence from changing document composition. MIRAGE's Generate prompt asks for the human opening verbatim~\cite{fu2025detectanyllm}; that design can reduce early separation.

\paragraph{Scoring the same checkpoint with one or two prompts.}
We fixed the primary adapted checkpoint, linear weights, and texts (1,000 pairs per MIRAGE partition). Using only the machine-oriented prompt, linearly weighted token negative log-likelihood yields .700/.305 macro-AUROC/TPR@5\%; using only the human-oriented prompt gives .872/.667. The rectified difference of the two log-likelihoods gives .989/.969. The contrast therefore adds discrimination beyond either prompt at the same model parameters.

\paragraph{Matched-backbone sequence baselines.}
On those same texts, Lastde~\cite{xu2024training} and SpecDetect~\cite{luo2026specdetect} use Qwen2.5-3B-Instruct, a 1,024-token cap, and their base statistics: multiscale divergence entropy and spectral energy, respectively. For SpecDetect we use the released frequency-feature routine with its amplitude normalization. Macro-AUROC/TPR@5\% is .546/.117 for Lastde and .573/.126 for SpecDetect, versus .770/.181 for ZS and .989/.969 for Adapted. Fast-DetectGPT~\cite{bao2024fastdetectgpt} uses the same Instruct scorer and Qwen2.5-3B Base as reference (.661/.222 macro). On DIG-Generate, Fast-DetectGPT gives .776/.392 and ZS gives .807/.203: ZS has higher AUROC, while Fast-DetectGPT detects more positives at 5\% FPR.

\paragraph{One threshold across MIRAGE.}
The main benchmark computes a separate ROC curve per partition. Pooling all 187,674 text records instead gives one ROC curve and one 5\%-FPR operating point per detector. Pooled AUROC/TPR@5\% is .7691/.1856 for ZS, .9900/.9696 for Adapted, .9792/.9618 for the authors' released English DetectAnyLLM (Qwen2-0.5B), .6667/.2223 for Qwen-Binoculars, and .6338/.2236 for Fast-DetectGPT (GPT-Neo-2.7B scorer, GPT-J-6B reference). The released DetectAnyLLM checkpoint differs from the published GPT-Neo-2.7B entry in main-paper Table~1.

\paragraph{Transfer to RAID.}
To test transfer to GPT-generated text outside MIRAGE, we kept the prompts and checkpoints fixed and sampled 1,000 human--machine pairs each for GPT-3.5-Turbo-0613 and GPT-4-0613 (seed 42) from the publicly labeled, unattacked RAID training release~\cite{dugan2024raid}, used here only for evaluation. Each generated document is matched to its human source. Pooling the two generators, ZS scores .7917/.1945 and Adapted scores .9978/.9965 (AUROC/TPR@5\%). Released DetectAnyLLM gives .9816/.9370, Fast-DetectGPT .9565/.8450, and Binoculars .6778/.2005 on these texts.

\paragraph{Single-GPU inference.}
We measured steady-state throughput and peak allocated memory on one RTX 3090 (FP16, scaled dot-product attention, one document per call, 600 texts, three runs after warm-up). ContraDetect caches the prompt prefixes and batches the two branches; Adapted merges the adapter before timing. ZS and Adapted score 15.26 and 14.75 texts/s, respectively, both at 8.16 GiB. Optimized Binoculars scores 12.30 texts/s at 12.55 GiB. This is 24\% and 20\% higher throughput and 35\% less allocated memory for the two ContraDetect variants. Section~E reports a separate eight-GPU benchmark.

\bibliography{references}